*To be submitted*

# How operational grammars shape the discovery of process trajectories in lithium-ion battery charging

Sergei V. Kalinin

Department of Materials Science and Engineering and Min H. Kao Department of Electrical Engineering and Computer Science, University of Tennessee, Knoxville, TN, USA

## Abstract

Discovering a process requires identifying a sequence of processing steps that drives a physical system toward a desired state. The same sequence can often be expressed in several ways. Here we explore how the choice of representation affects what a search can discover within a limited number of trials. As a model system, we use a physics-based model of lithium-ion battery charging. An operational grammar defines how to assemble a protocol from current- and voltage-controlled steps of variable duration and shape. Each protocol is specified before the trial. We compare charging time and gross lithium deposition as the cell charges from 20% to 80% state of charge. For each of four analytic grammars, we test random sampling, genetic algorithms and generative flow networks, each with and without selection by deep kernel learning. We also evolve sampled waveforms directly. Across the analytic searches, the grammar accounted for 51.5% of the variation in final Pareto hypervolume for charging time and gross deposition, compared with 12.9% for the search method. A ramp that tapered the charging current gave the lowest simulated gross deposition (12.15 mAh in 118.47 min). Of the 117 protocols on the pooled analytic Pareto front, 103 reached the target during the first step. Even when several representations can express the same protocol, the choice of grammar can strongly influence how readily a search finds it.

# 1. Introduction

Materials discovery often begins with a search over compositions and structures [1]. To make a material with the desired properties, we must also decide how to process it. Consider the deposition conditions for a thin film [2], the thermal history of an alloy [3], the field used to switch a ferroelectric [4] or the current used to charge a battery [5]. In each case, earlier processing steps change how the material responds to later ones. The sequence itself becomes an object of discovery.

Physical intuition, standard protocols and optimal control all help define which process trajectories to explore [3, 6, 7, 8]. The choice of variables sets limits on the search [9]. Varying only the amplitudes and durations of current pulses, for example, precludes a final voltage hold. A subtler problem arises when several representations can express the same trajectory. A linear current ramp can be specified by its two endpoints, by values at several interpolation nodes or by a linear trend with all Fourier amplitudes set to zero. A search with a limited number of trials may find this ramp more readily in one representation than in another.

We use battery charging to explore how representation affects discovery. Two protocols can deliver the same charge while producing different histories of polarization and lithium deposition [5, 10]. We specify each protocol in advance as a sequence of processing steps. The cell response determines when execution stops. The search can use that response to revise subsequent protocols, but it cannot change the remaining steps of the trial in progress. Building on the likelihood–operations–reward (LOR) framework [11], we distinguish three decisions. The representation defines the allowed steps and how they can be combined. The generator proposes new protocols. The allocation rule selects which proposals to evaluate. We use the term operational grammar for the rules that specify the form and composition of the steps. We compare four grammars in a lithium-ion cell model implemented in PyBaMM. For each grammar, we pair random sampling, a genetic algorithm (GA) and a generative flow network (GFlowNet) with either uniform selection or selection guided by deep kernel learning (DKL). We then examine what changes when the search edits sampled waveforms directly. In both studies the cell starts at 20% state of charge. Stopping when it first reaches 80% allows us to compare the time required and the lithium deposited to reach a common endpoint.

# 2. Prior work

We first review battery characterization and charging-protocol design, and then turn to the broader problem of optimizing characterization and processing trajectories. These two areas illustrate the distinction between measuring a system and discovering the sequence of operations that produces a desired response. In both, we follow how trajectories are described and how the next one is chosen.

## 2.1 Battery characterization and charging protocols

Battery characterization and protocol design draw on many of the same measurements. Features of the charge–voltage curve can reveal electrode changes during aging [12], and electrochemical impedance spectroscopy can separate responses on different time scales [13]. Interpretation is complicated by the coexistence of interfacial reactions, transport limitations and loss of active material [10]. In protocol design, we seek changes to the electrical history that limit an unwanted reaction while delivering the required charge.

Conventional constant-current/constant-voltage (CC–CV) charging illustrates how a switching rule shapes a protocol. Once the terminal voltage reaches a prescribed threshold, the charger holds that voltage and the current tapers [5]. Keil and Jossen found that the effect of continuous and pulsed charging on cycle life varied among three types of commercial 18650 cells and with operating conditions [6]. Studies of negative pulses in lithium iron phosphate cells and high-frequency pulses followed by a voltage hold examined the roles of pulse amplitude, repetition and endpoint [14, 15]. Schindler and co-workers used designed experiments to identify favorable current profiles [16]. Ha and co-workers introduced control pulses into a multistep protocol and examined lithium plating directly [17].

Multistage protocols require a choice of current at each step and a rule for advancing to the next. Ant-colony and particle-swarm methods have been used to search for current patterns [18, 19]. K. Liu and co-workers constructed Pareto fronts for charging time, energy efficiency and battery health [20], while Tahir and co-workers varied five successive currents using a Taguchi design [21]. C. Liu and co-workers assigned currents to voltage intervals and showed that the solution found by a GA changed with the interval width [22]. Kalk and co-workers used three-electrode measurements to choose current levels as a function of state of charge (SOC) [23].

Feedback control allows the next command to depend on the evolving state of the cell. Perez and co-workers derived minimum-time trajectories subject to electrochemical and thermal constraints [7] and studied how charging time trades off against predicted aging [8]. Model predictive controllers have been used to track charge and health targets [24], limit growth of the solid electrolyte interphase [25] and introduce discharge pulses to promote lithium stripping [26]. The choice of constraint matters. Limiting the plating overpotential and limiting the surface concentration of lithium lead to different control problems [27]. Oehler and co-workers checked model estimates of anode potential against a micro-reference electrode before using them for feedback control [28]. The binding constraints can also vary from cell to cell [29]. Yang and co-workers used temperature as an additional control variable, briefly heating the cell to suppress plating during fast charging [30].

Learning between trials poses a different challenge. Measuring cycle life can take much longer than executing a charge. Early cycling data can predict lifetime [31], and Kenney and co-workers found that a structured Gaussian process informed by prior data matched the accuracy of a Bayesian neural network while improving uncertainty estimates for capacity fade [32]. Attia and co-workers combined early prediction with Bayesian selection among 224 six-step protocols designed to reach 80% SOC in ten minutes [33]. Tucker and co-workers related this fixed-time problem to optimal control [34]. Subsequent studies have used cycling data to optimize predicted lifetime and capacity at the degradation knee jointly [35], tested protocols from constrained Bayesian optimization on pouch cells [36] and used reinforcement learning in simulation to adapt charging as a cell aged [37].

## 2.2 Representing and optimizing process trajectories

Bayesian optimization (BO) is a standard approach to process design when each experiment is costly as have been demonstrated for laser pulses [38, 39], quantum control fields [40, 41] and robot paths [42, 43]. However, varying every time sample independently can leave too many variables to explore in a few trials. Choosing a few control points simplifies the search but restricts the available shapes.

In a common form of BO, a Gaussian process predicts the response and estimates its uncertainty. An acquisition function uses both to select the next experiment [44]. Applications include thin-film synthesis [2] and heat treatment [3]. In ultracold-atom experiments, BO identified evaporation ramps that differed markedly from hand-designed ramps yet achieved similar efficiencies [45, 46]. Other examples include laser pulses for wakefield acceleration [47], product transitions in chemical plants [48], reactor feed profiles [49] and voltage pulses for serotonin detection [50].

To explore a broader range of trajectories, one can perform BO in the latent space of a variational autoencoder (VAE). The encoder compresses each trajectory into a few coordinates. The decoder converts a point selected by BO into a new trajectory. Gómez-Bombarelli and co-workers used a Gaussian process to search a VAE latent space for molecules with desired properties [51]. In robotics, latent representations have been used to compare simulated motions [52], generate grasp trajectories [53] and model movement primitives with Gaussian processes [54]. In our earlier work, Valleti and co-workers trained a VAE on electric-field histories and used BO in its latent space to optimize the response of a ferroelectric lattice model [9].

A feature that contributes little to the average reconstruction error can have a large physical effect. A decoder might, for example, smooth out a brief current peak that promotes lithium deposition. Strategies for improving latent space optimization include predicting where decoding will succeed [55], emphasizing high-performing examples during training [56] and learning representations of both inputs and intermediate responses [57]. Our analysis of VAEs showed that strong regularization can blur class boundaries and too few latent dimensions can obscure distinct sources of variation. Rare states may remain unresolved or occupy isolated regions [58].

An alternative is to use the measured response to learn which trajectories are similar. Deep kernel learning (DKL) trains a neural network and a Gaussian process jointly, allowing to build target-optimized representations. The network learns the features that define the covariance between candidates [59]. The Gaussian process then predicts the response and estimates the uncertainty needed to guide exploration. Applications include spectroscopy in scanning transmission electron microscopy [60], multiscale sampling in scanning tunneling microscopy [61], channel selection in piezoresponse measurements [62], plasma mirror design [63] and electrolyte discovery [64]. Valleti and co-workers showed that the response can vary more smoothly across a DKL representation of processing histories than across a VAE representation [65]. However, the limitation of DKL is that it can rank candidate trajectories but cannot generate them on its own. Slautin and co-workers combined DKL with a VAE to guide generation toward a target property [66]. Even then, accurate prediction did not guarantee faithful reconstruction. In waveform design, the search would still depend on the decoder’s ability to reproduce rare but important features [58, 66].

Genetic algorithms generate trajectories by mutating and recombining existing ones. When evaluations are costly, a surrogate can select which offspring to test [67, 68]. Applications include cure cycles for thick laminates [69] and deposition paths in additive manufacturing [70]. Valleti and co-workers used DKL to select genetically generated electric-field histories for simulation [71]. Liu and co-workers applied this strategy in scanning probe microscopy to discover bias waveforms that modify the electromechanical response of a ferroelectric film [4].

A GFlowNet learns to construct diverse objects step by step, with sampling probabilities proportional to their positive rewards [72, 73]. Trajectory balance uses the reward of the completed object to train the generator [74]. Extensions accommodate continuous actions [75] and multiple objectives [76]. Applications include crystal structures [77] and catalyst surfaces [78]. Both genetic algorithms and GFlowNets can propose more trajectories than the experimental budget allows us to test.

To jointly describe these strategies, we have proposed likelihood–operations–reward (LOR) framework [11]. Here, likelihood describes which trajectories the initial data or prior assumptions favor. Operations determine which new trajectories the search can construct, and the reward assigns a value to each outcome. A high reward has little influence if the search rarely proposes the corresponding waveform. A change of grammar can make that same waveform accessible through a single edit to a common starting protocol. In our FerroSim study, the waveform complexity needed to improve on a simple electric-field pulse depended on the representation [11]. Here we examine how the choice of grammar affects the charging protocols discovered within a fixed simulation budget.

## 3. Charging as a problem of trajectory discovery

A charging protocol specifies what the charger will do. The resulting trajectory describes how the cell responds. We distinguish the two because the response determines how much of the protocol the cell experiences and how much lithium is deposited in the process.

### 3.1 From a prescribed protocol to a cell trajectory

Each simulation starts from the same initial cell state. The internal state $x(t)$ includes solid and electrolyte concentrations, potentials and variables describing side reactions. Each processing step specifies a control mode $m$ and a command $u(t)$. We prescribe current and record the voltage response ($m = I$), or prescribe voltage and record the current response ($m = V$). The cell model $\Phi$ maps the proposed protocol $p$ to the trajectory and its outcome,

$$\Phi(p; x_0, \theta) = \{x(t), I(t), V(t), s(t), D(t), \text{status}\}_{0 \le t \le t_{\text{end}}}, \tag{1}$$

where $\theta$ denotes the fixed cell parameters, $s$ the calibrated SOC and $D$ the lithium plating observables. Holding the initial state and parameters fixed lets us examine the effects of the protocol without introducing cell-to-cell variation.

We write a protocol as an ordered sequence of processing steps,

$$p = [(m_i, d_i, \mathbf{c}_i)]_{i=1}^{N}, \qquad T_p = \sum_{i=1}^{N} d_i. \tag{2}$$

where $m_i$ specifies the mode of step i, $d_i$ its planned duration and $\mathbf{c}_i$ its shape parameters, including phase where applicable. The number of steps can vary, and the planned duration $T_p$ cannot exceed the time horizon $H$. Because $x(t)$ evolves, the same step can produce different responses at different points in a charge. Among protocols that reach the target, we seek to minimize both charging time and a measure of lithium plating,

$$\min_{p \in \mathcal{P}} [t_{80}(p), D_k(p)] \quad \text{subject to} \quad s(t_{80}) = 0.8, \tag{3}$$

for each measure $D_k$ separately. A scalar utility guides the search. Once a set of trajectories has been simulated, only charging time and the chosen plating measure determine Pareto membership.

### 3.2 Stopping at a common state of charge

At a fixed time, a protocol may appear to suppress lithium deposition simply because it has delivered less charge. Requiring every protocol to finish with a voltage hold would prescribe part of the solution. We instead compare protocols at the same SOC and allow the charging time and final control mode to vary.

Charging time is the first time the simulated cell reaches 80% SOC,

$$t_{80} = \inf\{t \in [0, T_p] : s(t) \ge 0.80\}. \tag{4}$$

If the cell reaches the target before any other stopping event, we evaluate the plating measures at $t_{80}$. If the program ends, a physical limit intervenes or the solver fails first, we retain the status and any available observations. Only successful trials enter the Pareto fronts.

A cell may reach the target partway through a step. In that case the rest of the step and all later steps have no effect on the outcome. We record both the proposed protocol and the portion executed (Figure 1). The GA can use the executed portion as a parent. DKL and the GFlowNet learn from the original proposal and its outcome.

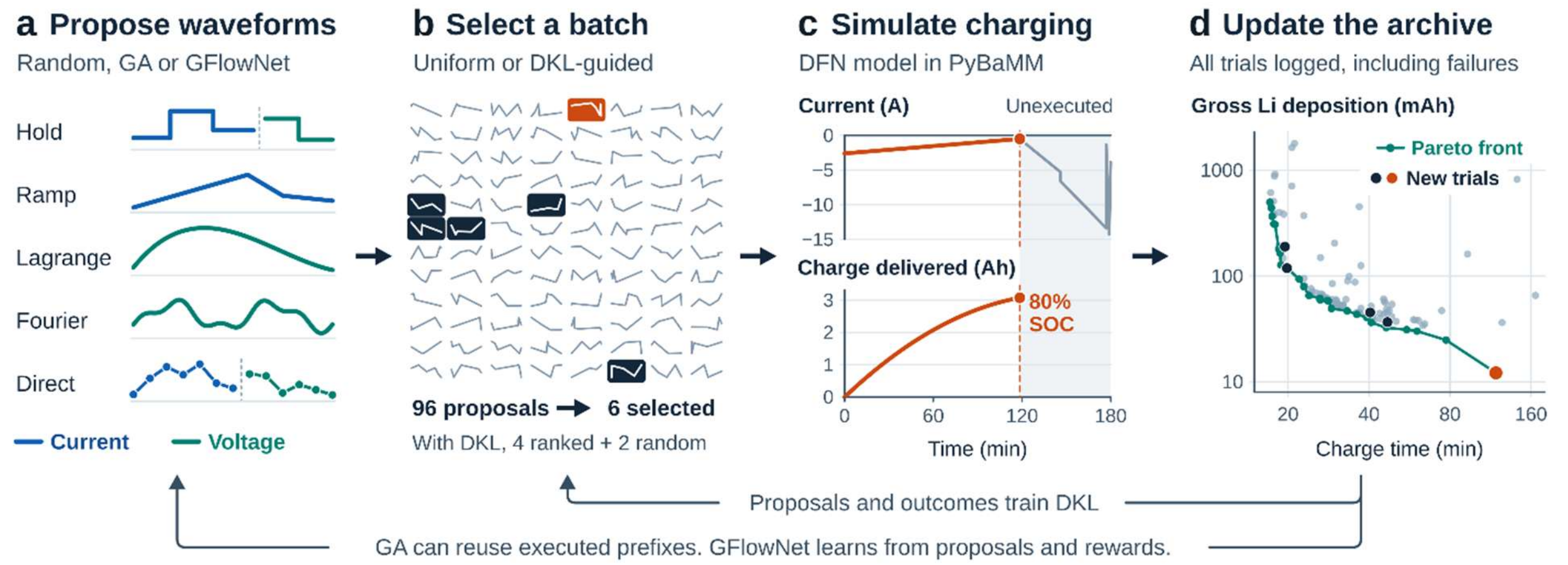

**Figure 1.** From proposed protocols to simulated outcomes. (a, b) Each generator proposes 96 waveforms. Uniform selection draws six at random. DKL-guided selection combines the four highest-ranked proposals with two random draws. (c, d) In generation 17 of the ramp DKL-GFlowNet search (seed 42), the highlighted ramp reached 80% SOC in 118.47 min. The gray portion was never applied. The green line connects the nondominated successful trials. The archive also retains incomplete and failed trials.

### 3.3 Electrochemical model and calibration

We use the Doyle–Fuller–Newman (DFN) porous-electrode model [79] in PyBaMM [80] with the OKane2022 parameter set and partially reversible lithium plating [81]. The model resolves concentrations, potentials and reaction rates across the cell. We calibrate SOC from the volume-averaged lithium concentration in the negative electrode. Section S1 describes the calibration, numerical solution and control limits.

### 3.4 What the four plating measures capture

Lithium deposited early in a charge may subsequently strip or become electrically isolated. To distinguish these histories, we track active and isolated lithium separately. In Eqs. (5)–(7), time is in seconds and distance is in meters. Let $c_{\mathrm{Li}}(x,t)$ and $c_{\mathrm{dead}}(x,t)$ be the local concentrations of active metallic lithium and electrically isolated lithium in the negative electrode. With effective electrode area $A_e$, Faraday constant $F$ and thickness coordinate $x$, the active inventory in mAh is

$$Q_{\mathrm{Li}}(t) = \frac{A_e F}{3.6} \int_{\Omega_n} c_{\mathrm{Li}}(x,t)\,dx. \tag{5}$$

Here 1 mAh equals 3.6 coulombs. The volumetric plating current density $j_{\mathrm{pl}}(x,t)$ is expressed in $\mathrm{A\ m^{-3}}$. Negative values of $j_{\mathrm{pl}}$ correspond to deposition. We integrate the deposition rate wherever it is positive, without subtracting lithium subsequently stripped, to obtain gross deposition,

$$D_{\text{gross}} = \frac{A_e}{3.6} \int_0^{t_{80}} \int_{\Omega_n} \left[-j_{\text{pl}}(x,t)\right]_+ \, dx \, dt. \tag{6}$$

The subscript “+” denotes the positive part. We also calculate the largest active inventory during charging, the increase in isolated (“dead”) lithium by the end of charging and the time integral of active inventory, or exposure. The factor 1/60 converts seconds to minutes in Eq. (7c).

$$D_{\text{peak}} = \max_{0 \le t \le t_{80}} Q_{\text{Li}}(t), \tag{7a}$$

$$D_{\text{dead}} = \frac{A_e F}{3.6} \int_{\Omega_n} \left[c_{\text{dead}}(x, t_{80}) - c_{\text{dead}}(x, 0)\right] \, dx, \tag{7b}$$

$$D_{\text{exp}} = \frac{1}{60} \int_0^{t_{80}} \left[Q_{\text{Li}}(t)\right]_+ \, dt. \tag{7c}$$

Gross deposition, peak inventory and dead lithium are expressed in mAh, and exposure in mAh min. Repeated deposition and stripping can produce a large cumulative deposit even if little metal accumulates at any one time. Dead lithium and exposure, by contrast, are closely linked here. With a constant solid electrolyte interphase (SEI), the model converts active metal to dead lithium at a rate proportional to the active inventory. The increase in dead lithium is therefore approximately $6.0 \times 10^{-5}$ $\text{min}^{-1}$ times the exposure. We report both quantities in their physical units, recognizing that they give essentially the same ranking (Section S1).

## 4. Operational grammars for charging protocols

Each processing step occupies a segment of the waveform. A grammar specifies the shapes available within a segment and how segments can be combined. The key requirement for evolution is that a step cut short by the SOC target can be reused without changing the command that was applied.

### 4.1 Four ways to specify a processing step

Specifying a command every two minutes for a 180 min charge requires about 90 values. Changing one value is straightforward, but changing the slope of an entire ramp may require coordinated changes to many samples. A global Fourier series offers a compact description of some shapes, yet makes it difficult to edit one part of the waveform independently. A sequence of steps supports both local edits and changes in control mode.

The four grammars differ in the shape of each step. For a step of duration $d$, we define normalized local time $\tau = (t - t_i)/d \in [0,1]$. The command is in amperes or volts according to the mode. A hold requires one value $c_0$ and a ramp requires two endpoints,

$$u_{\text{hold}}(\tau) = c_0, \qquad u_{\text{ramp}}(\tau) = c_0 + (c_1 - c_0)\tau. \tag{8}$$

A Lagrange polynomial of degree q is specified by its values at q + 1 Chebyshev–Lobatto nodes, $\xi_j = \left(1 - \cos(\pi j/q)\right)/2$. Interpolation gives

$$u_{\text{Lag}}(\tau) = \sum_{j=0}^{q} c_j \prod_{k \ne j} \frac{\tau - \xi_k}{\xi_j - \xi_k}. \tag{9}$$

Each nodal value is a physical setpoint. Between nodes the polynomial can exceed the range of these values, so we record the raw command and the command applied after clipping.

The Fourier grammar adds harmonic pairs to a linear ramp. A separate phase interval $[a, b]$ specifies which part of the waveform the step traverses,

$$v = a + (b - a)\tau, \tag{10a}$$

$$u_{\text{F}}(\tau) = c_0 + (c_1 - c_0)v + \sum_{k=1}^{K} \left[A_k \sin(2\pi k v) + B_k (\cos(2\pi k v) - 1)\right]. \tag{10b}$$

Over the full phase interval, the harmonic correction vanishes at both endpoints. Specifying phase and duration independently lets us shorten a step without compressing a whole period into the time that remains.

## 4.2 Preserving a step when charging stops early

Suppose the cell reaches 80% SOC halfway through a current ramp. Retaining the planned endpoint and simply halving the duration would double the slope. Keeping the entire ramp would allow later generations to inherit a command whose second half was never tested. We therefore discard unused steps and represent the final step exactly as it was applied. The same operation lets us split a step or exchange parts of two protocols at arbitrary times.

For a retained interval $[\alpha, \beta]$ in normalized time, the new command is $u'(\tau) = u(\alpha + (\beta - \alpha)\tau)$ and its duration is $d' = d(\beta - \alpha)$. A hold changes only in duration. A ramp takes the values $u(\alpha)$ and $u(\beta)$ as its new endpoints. A polynomial of degree $q$ retains degree at most $q$ under this change of time coordinate. Evaluating the original polynomial at $\alpha + (\beta - \alpha)\xi_j$ gives the new nodal values and preserves the command up to floating-point precision.

In general, a fraction of a Fourier period cannot be represented as a new full period of the same order by reassigning coefficients. We keep the coefficients and restrict the phase instead. For an original phase interval $[a, b]$, the new endpoints are

$$a' = a + (b - a)\alpha, \qquad b' = a + (b - a)\beta. \tag{11}$$

Thus each grammar can represent any retained portion of one of its steps. Figure S1 illustrates this property, known as closure under restriction. Pointwise voltage clipping gives the same retained command whether applied before or after restriction. We preserve the actual duration of the final step even when it falls below the minimum allowed for a proposed step. Duration limits apply again when offspring are edited.

## 4.3 Mutation and crossover

A mutation can change the amplitude, duration, shape or control mode of a step. It can also insert, extend, delete, reorder, split or merge steps, rescale the duration of the entire protocol or change the phase of a Fourier segment. Changing duration preserves the normalized shape. When a mutation switches control modes, each coefficient retains its relative position within the new command range. The simulation then determines the response to the new physical command.

Crossover exchanges complete steps, parts of steps or compatible shape parameters between parents. Splitting and partial exchanges use the exact restriction in Section 4.2. Merging steps may require an approximation. Every offspring selected for simulation receives its own outcome. For a given grammar and seed, all methods start from the same simulated protocols. The ramp, Lagrange and Fourier grammars share linear starting waveforms. The hold grammar uses separately simulated staircase approximations. The GA can also retain incomplete protocols for further editing and introduce new random candidates (Section S2).

## 4.4 Editing sampled waveforms directly

We also let the search edit individual setpoints. In this direct representation, a block consists of current or voltage values at ordered times. We interpolate linearly between adjacent samples in a block. A change of control mode starts a new block, so interpolation never mixes amperes and volts. If the target is reached between samples, we append the interpolated command at the event time and discard all subsequent samples.

Direct edits can introduce a pulse, change a local slope, smooth a region or shift a feature in time. They can also stretch, insert, remove or exchange intervals and switch the control mode. These operations let the search modify an early feature while leaving a later one intact. Section S5 describes the initial waveforms, sampling resolution and validation of the edits.

## 5. Generating protocols and selecting simulations

At each generation, we first propose 96 candidate protocols and then select six for simulation. Separating these decisions lets us apply the same selection rule to different generators and compare selection rules for a given generator.

### 5.1 Random sampling and genetic search

We pair each of three generators (Random, GA and GFlowNet) with uniform or DKL-guided selection. These six combinations define the search methods for the analytic grammars. Both GA and GFlowNet can learn from previous trials under either selection rule.

Random sampling draws a new protocol independently of previous outcomes. The GA selects parents from earlier simulations, then applies mutation and crossover. It can extend an incomplete protocol or modify the executed portion of a successful one. For the analytic searches, shorter charging times and less gross deposition both increase the utility of a successful protocol. Incomplete and failed trials receive penalties that depend on the outcome and progress toward the target (Section S3.1).

### 5.2 Selecting a batch with deep kernel learning

DKL estimates the outcome of a proposed waveform and the uncertainty in that estimate [59]. Both can be unreliable far from the training data.

Before a simulation, the selector knows the planned commands and durations. The resulting SOC and the cell response are unknown. We sample the proposed waveform, normalize current and voltage separately and encode the mode, presence and duration of each step. A neural network maps these inputs to features used in the Gaussian process covariance,

$$k_\psi(p, p') = \sigma_f^2 \exp\left[-\frac{\|h_\psi(p) - h_\psi(p')\|^2}{2\ell^2}\right]. \tag{12}$$

We estimate the likelihood of reaching the target separately from the expected time and deposition conditional on success. Combining these estimates with the penalty for failure gives a predicted utility and uncertainty. An upper confidence bound [44] ranks the candidates. We take the four highest ranked and draw two more uniformly from the remaining pool. With uniform selection, all six are drawn at random. Section S3.2 gives the model and selection details.

### 5.3 Learning a distribution over charging protocols

A GFlowNet learns to sample protocols in proportion to a positive reward relative to a reference policy [73]. For the analytic grammars it selects a control mode, duration and shape, then decides whether to append another step. Each partial program has a single predecessor, so its backward transition probability is one.

Let $P_\eta$ and $P_0$ denote the learned and reference policies, $Z$ the learned normalizing constant and $r(p)$ the signed utility. For each action $a$ along the construction path $\tau$, we compare the two policies given the preceding actions. The trajectory-balance loss [74] is

$$\mathcal{L}_{\mathrm{TB}} = \left[\log Z + \sum_{a \in \tau} \log \frac{P_\eta(a|\mathrm{prefix})}{P_0(a|\mathrm{prefix})} - \beta_f r(p)\right]^2. \tag{13}$$

For a protocol reaching 80% SOC, the positive reward depends on the time to the target and the gross lithium deposited by then,

$$R_\lambda(p) = e^{\beta_f r_\lambda(p)} = \exp\left(-2\beta_f \lambda \, \frac{t_{80}(p)}{180\ \text{min}}\right)\left(1 + \frac{D_{\text{gross}}(p)}{50\ \text{mAh}}\right)^{-2\beta_f(1-\lambda)}. \tag{14}$$

We set $\beta_f = 1$. The analytic searches use $\lambda = 0.5$, so the utility in Eq. (13) is the logarithm of the balanced reward in Eq. (14). In the direct searches, we also test $\lambda = 1$, which rewards speed alone among successful trials. Section S3.1 specifies the penalties for failure.

For sampled waveforms, the GFlowNet fills in groups of setpoints at several scales and can reconstruct masked regions of an existing waveform. Both generators learn from the original proposals and their outcomes. Training on the shortened waveform would assign the reward to a different sequence of construction decisions (Sections S3.3 and S5).

## 6. Comparing searches under a fixed simulation budget

Each combination of grammar, search method and seed received 240 new simulations in 40 batches of six. Four analytic grammars, six methods and three seeds gave 72 searches. Within a grammar and seed, all methods shared the same starting protocols. The direct study used the same budget per method and seed, a larger initial set and two reward choices for flow generation. Pooling the analytic grammars therefore combines 960 new simulations per method and seed, compared with 240 in the direct study.

For each search, we track the completion rate, the trade-offs found to date and the shapes of the waveforms in each new batch. We count all new simulations when reporting completion. Among those reaching 80% SOC, we construct a separate Pareto front for charging time and each plating measure. A protocol lies on the front if no other observed protocol improves one objective without worsening the other.

To measure coverage, we calculate the fraction of a fixed time–plating rectangle dominated by the front. This normalized hypervolume grows when the search finds a faster protocol at comparable deposition or reduces deposition at a given time. We compare both final coverage and coverage averaged over the search, which gives greater weight to early gains. Section S3.4 defines the reference rectangles and the fraction of variation associated with each grammar and method. We examine the latest batches separately to track changes in charging time, deposition and waveform complexity.

## 7. Results for the four analytic grammars

We compare the charging histories on the observed Pareto fronts, the rate at which those fronts improve and the complexity of the waveforms that produce them.

### 7.1 Charging time and lithium deposition

The ramp grammar produced both extremes of the pooled front (Figure 2a). A rising voltage ramp charged the cell fastest. A ramp that tapered the charging current produced the least gross deposition. Ramps also covered much of the intervening front, with contributions from the other grammars.

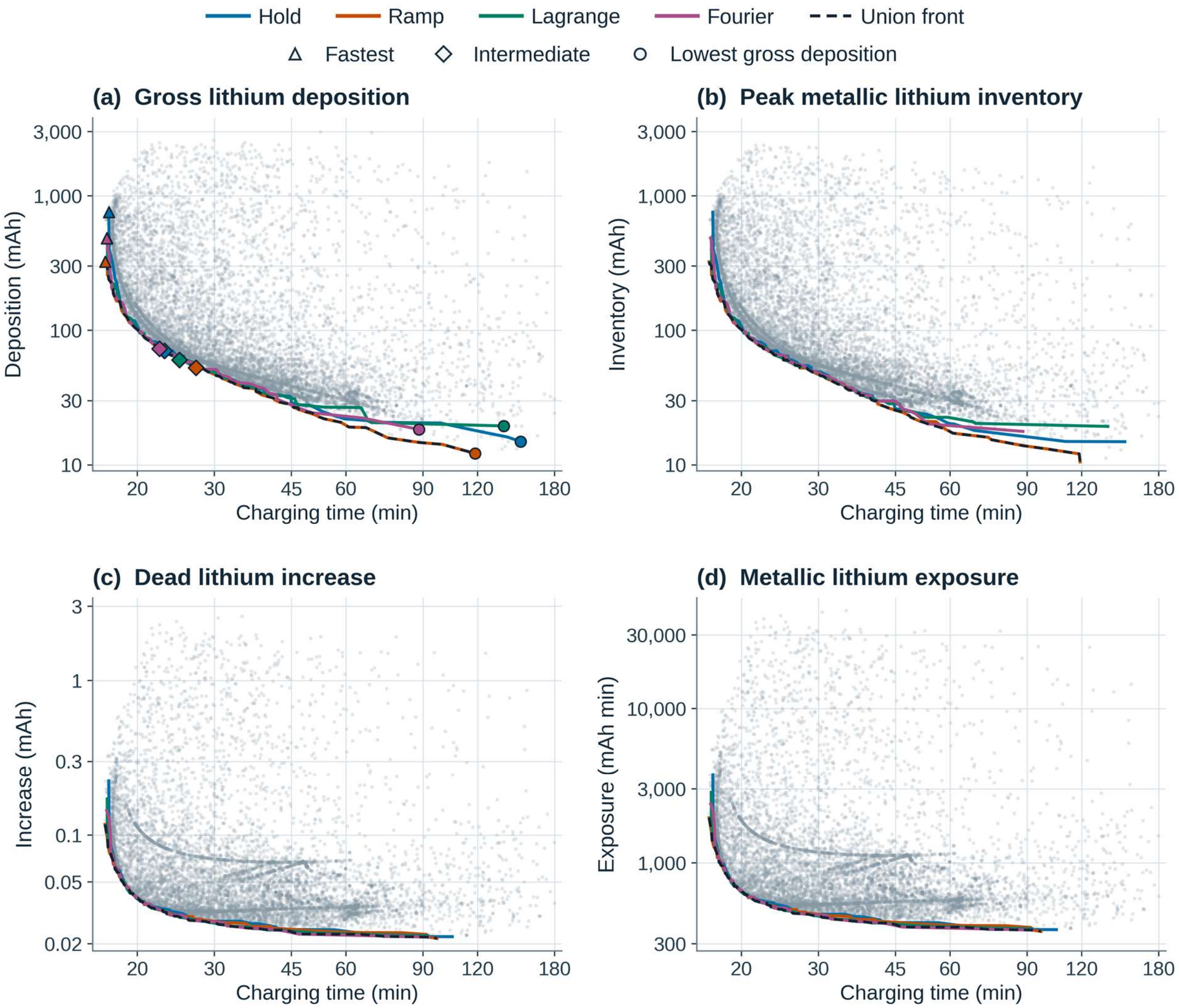

**Figure 2.** Charging time versus (a) gross deposition, (b) peak metallic lithium inventory, (c) increase in dead lithium and (d) exposure. Gray points show successful simulations across three seeds. Colored lines show fronts by grammar. Dashes show the pooled front. Triangles, diamonds and circles in (a) mark the three examples per grammar in Figure 3.

The wide range of deposition at similar charging times reflects different electrical histories. Peak inventory favors different histories from gross deposition because some of the deposited lithium can strip again. Dead lithium and exposure give nearly identical fronts (Section 3.4). Figure 3 shows how the cell was charged. Among the protocols with the least deposition, the ramp tapered the current, while the Lagrange and Fourier protocols controlled voltage. Even a slowly varying voltage can cause a large initial current.

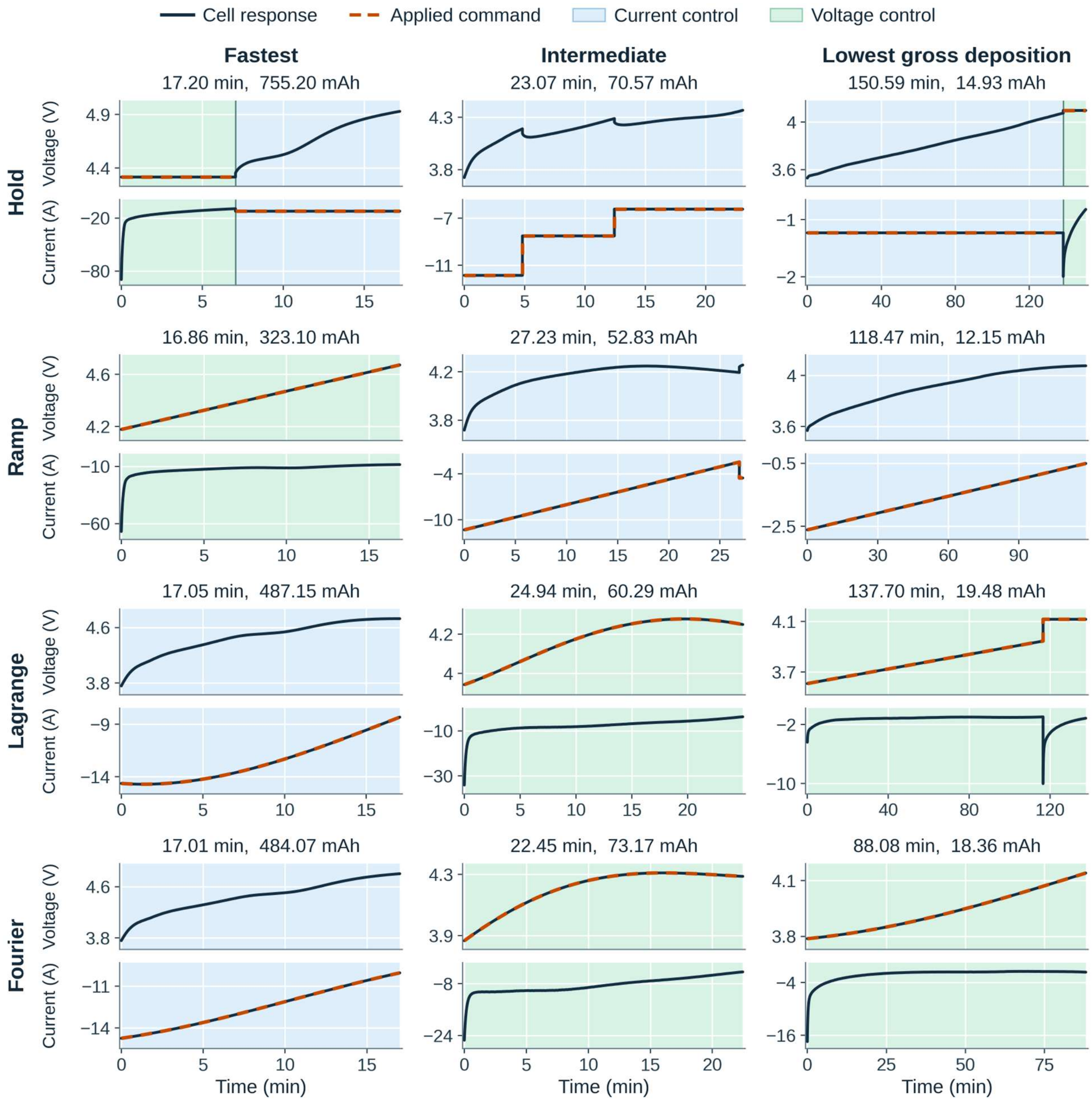

**Figure 3.** The fastest, an intermediate and the lowest-deposition protocol on each grammar’s front. Solid curves show simulated voltage and current up to 80% SOC. Orange dashes mark the command. Blue and green shading denote current and voltage control. Negative current denotes charging. Axis ranges vary. See Section S4.6 for protocol identifiers.

## 7.2 How grammar and search method affect Pareto coverage

GFlowNet with holds and uniform selection completed the most charges (88.3%). DKL-GFlowNet with ramps achieved the largest mean final hypervolume for charging time and gross deposition (0.687). Figure 4 compares both outcomes across all 24 combinations.

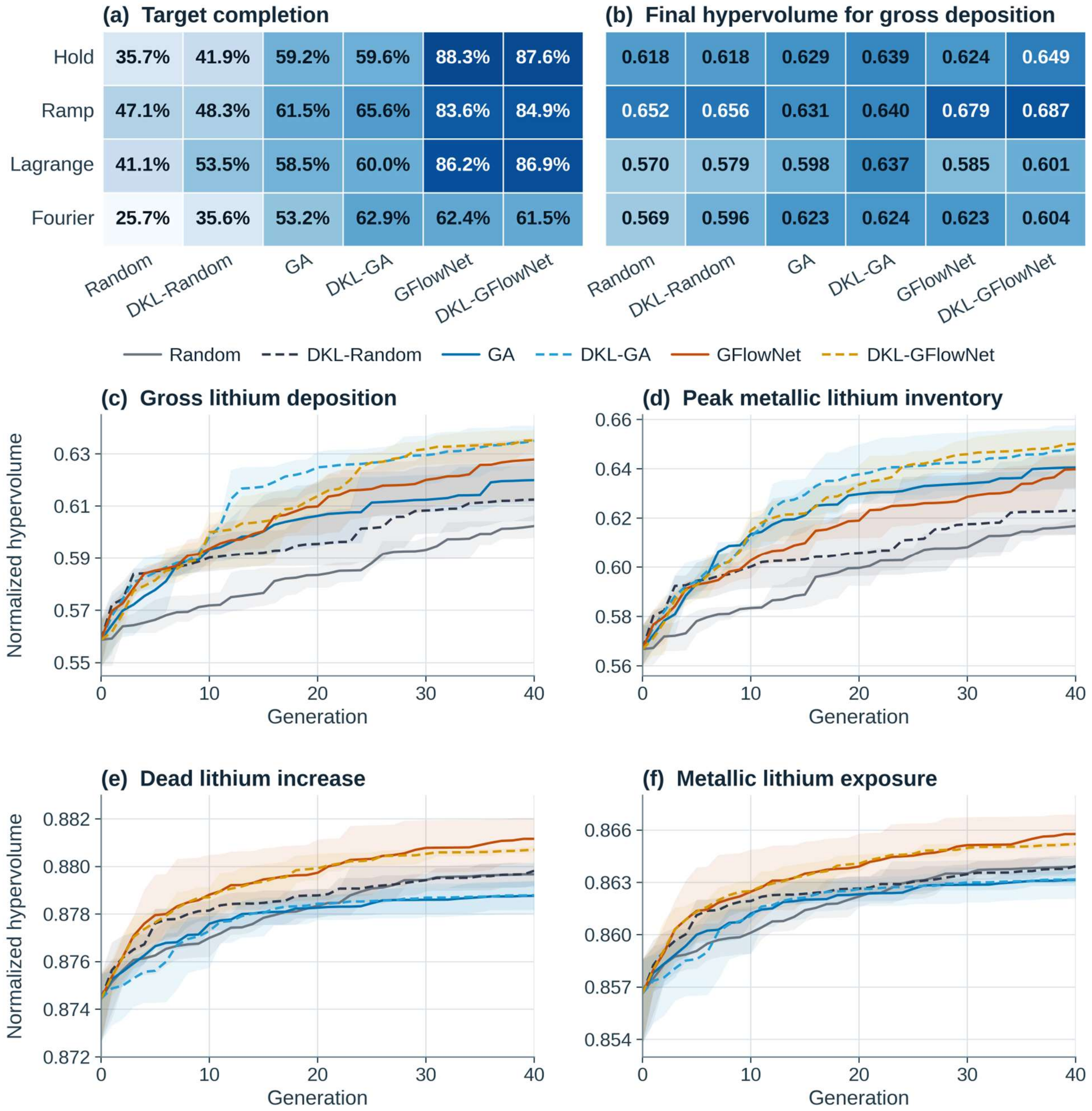

**Figure 4.** (a) Percentage of 720 new simulations per grammar and method reaching 80% SOC. (b) Mean final hypervolume for time and gross deposition across three seeds, including initialization. (c–f) Normalized cumulative hypervolume for time paired with gross deposition, peak inventory, dead lithium and exposure. Lines show means over the four grammars and three seeds. Bands span the three seed means.

Across the 72 analytic searches, the grammar accounted for 51.5% of the variation in final time–deposition hypervolume and the search method for 12.9%. For hypervolume averaged from initialization through generation 40, the corresponding shares were 46.1% and 16.7%. The pattern was similar for peak inventory. For dead lithium and exposure, the contributions were comparable at generation 40.

Uniform random sampling of ramps gave a mean final hypervolume of 0.652. This slightly exceeded the highest mean for any method in another grammar (0.649 for DKL-GFlowNet with holds), although the difference was small relative to the variation across seeds.

Averaged across grammars, DKL-GA and DKL-GFlowNet reached nearly identical coverage for gross deposition (Figure 4c). GFlowNet with uniform selection gave the highest mean coverage for dead lithium and exposure (Figure 4e,f). The ranges across seeds overlapped for the leading methods.

## 7.3 How successive batches of protocols change

A single discovery can extend the front even if most new protocols perform poorly. Figure 5 shows the successful charges in each batch. Random sampling produced long tails toward high deposition. With DKL-GA, mean deposition fell as the search favored slower charges. DKL-GFlowNet found many fast charges while retaining a broad deposition distribution. Similar final coverage thus arose from different populations of protocols.

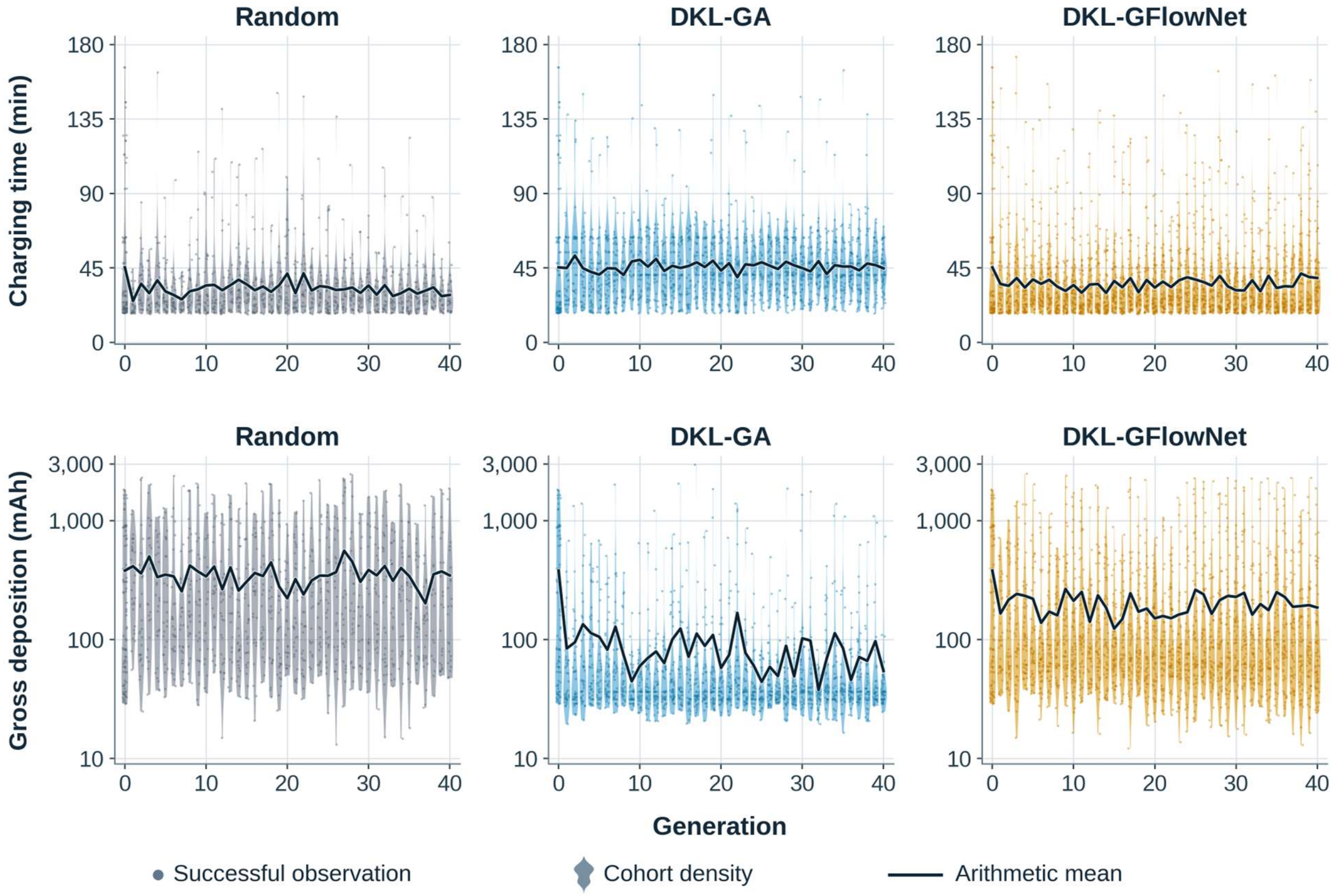

**Figure 5.** Charging time and gross deposition among new successful trials, pooled by generation across four grammars and three seeds. Each successful starting protocol appears once at generation zero. Points show trials, violins show distributions and lines show arithmetic means. Deposition uses a logarithmic axis and densities in log space. Figures S2 and S3 show all six methods.

### 7.4 Number of processing steps used to reach 80% SOC

Of the 117 protocols on the pooled analytic time–deposition front, 103 reached 80% SOC during the first processing step. A proposed protocol could contain up to twelve steps, but a late step had no opportunity to influence the outcome if the first one delivered the required charge. Whether restricting the search to one step from the outset would yield a similar front remains open.

Both GFlowNet methods often reached the target in one step. Random and genetic searches tended to execute several steps and switched more often between current and voltage control. For the genetic methods, the mean number of executed steps increased modestly over successive generations. Current control was more common than voltage control for all six methods. Within a step, the realized Lagrange and Fourier waveforms often required fewer terms to describe their shapes than their nominal orders suggest (Figure S4 and Section S4.5).

## 8. Results for directly sampled waveforms

We next explored whether editing individual setpoints could yield a better time–deposition trade-off than varying the parameters of each step. We kept the cell model, time resolution, stopping rule and seeds fixed. The direct search combined Random and GA with either selection rule and tested both selection rules for each of the two GFlowNet rewards. These eight methods used the larger initial set described in Section S5.

The starting waveforms already spanned fast charges with high deposition and slower charges with little deposition (Figure 6). Genetic edits extended the front and produced the direct waveform with the least gross deposition. GA achieved the highest mean time–deposition hypervolume, while the balanced GFlowNet with DKL had the highest completion rate. Rewarding speed alone gave faster successful charges at the cost of higher gross deposition and fewer completions.

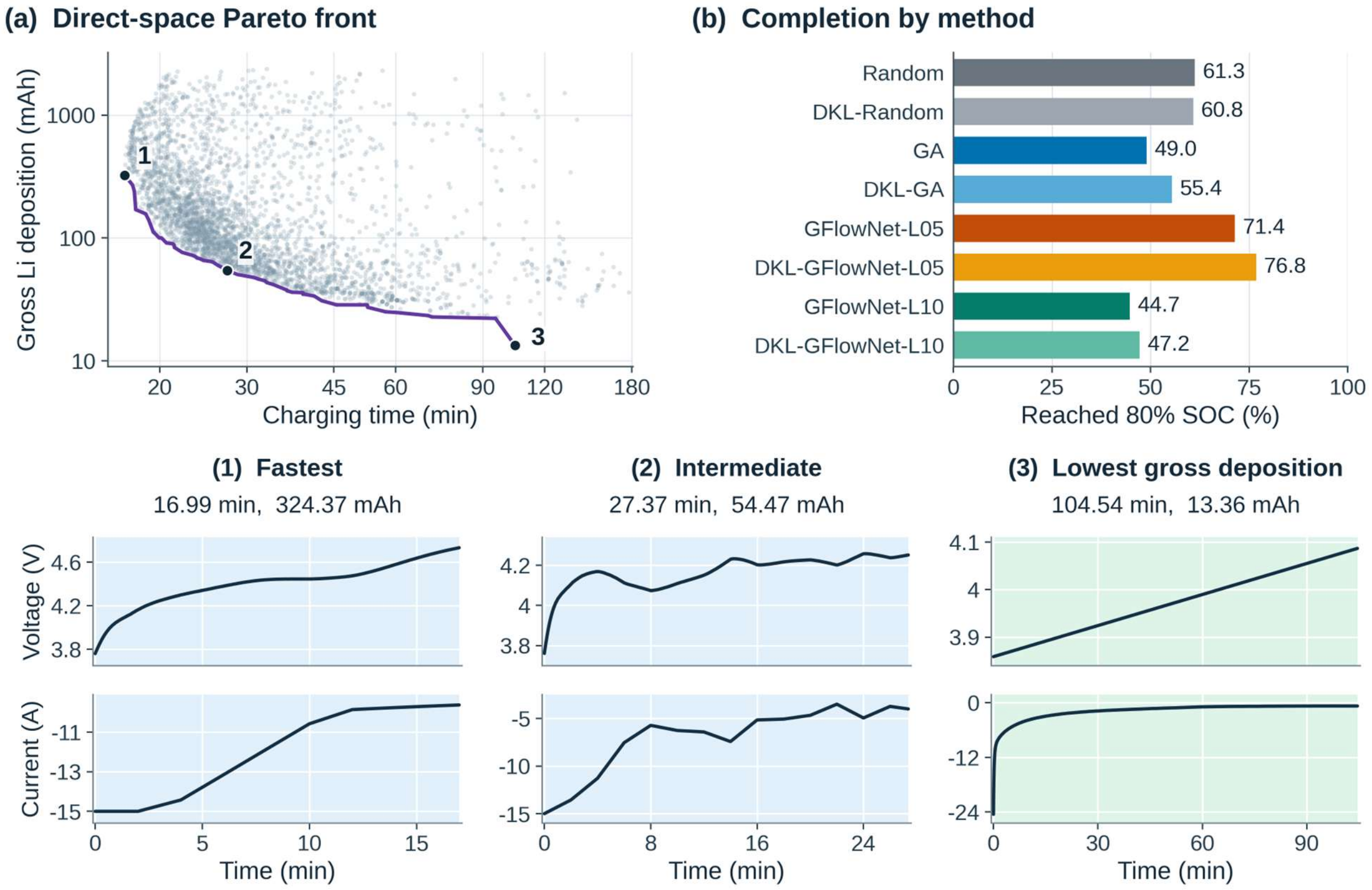

**Figure 6.** Direct search over sampled waveforms. (a) Successful simulations across three seeds, including the initial designs, and their pooled Pareto front. (b) Percentage of new trials reaching 80% SOC. L05 and L10 denote $\lambda = 0.5$ and 1, respectively. (1–3) Voltage and current for three points on the front, from the fastest charge to the least deposition. Blue and green shading indicate current and voltage control. Negative current denotes charging. Axis ranges vary.

Figure 7 compares the protocols with the least gross deposition in each representation. The tapering current ramp deposited 12.15 mAh in 118.47 min. The direct GA protocol raised the voltage gradually and deposited 13.36 mAh in 104.54 min. It shortened the charge by 11.8% while increasing gross deposition by 10.0%. Among the five examples, the Fourier protocol was fastest. The hold and Lagrange protocols took longer than the ramp.

The initial current of the direct protocol reached 24.55 A in magnitude, exceeding the 15 A diagnostic limit. The ramp remained within the diagnostic window of 3.4–4.2 V and $|I| \leq 15$ A. Only 2.85% of successful analytic trials and 0.96% of successful direct trials met both limits throughout the sampled trajectory. Among those trials, the least gross deposition was 12.15 mAh for the ramp and 22.16 mAh for a direct waveform. These are retrospective comparisons. Enforcing the limits during the search could change both fronts (Section S7).

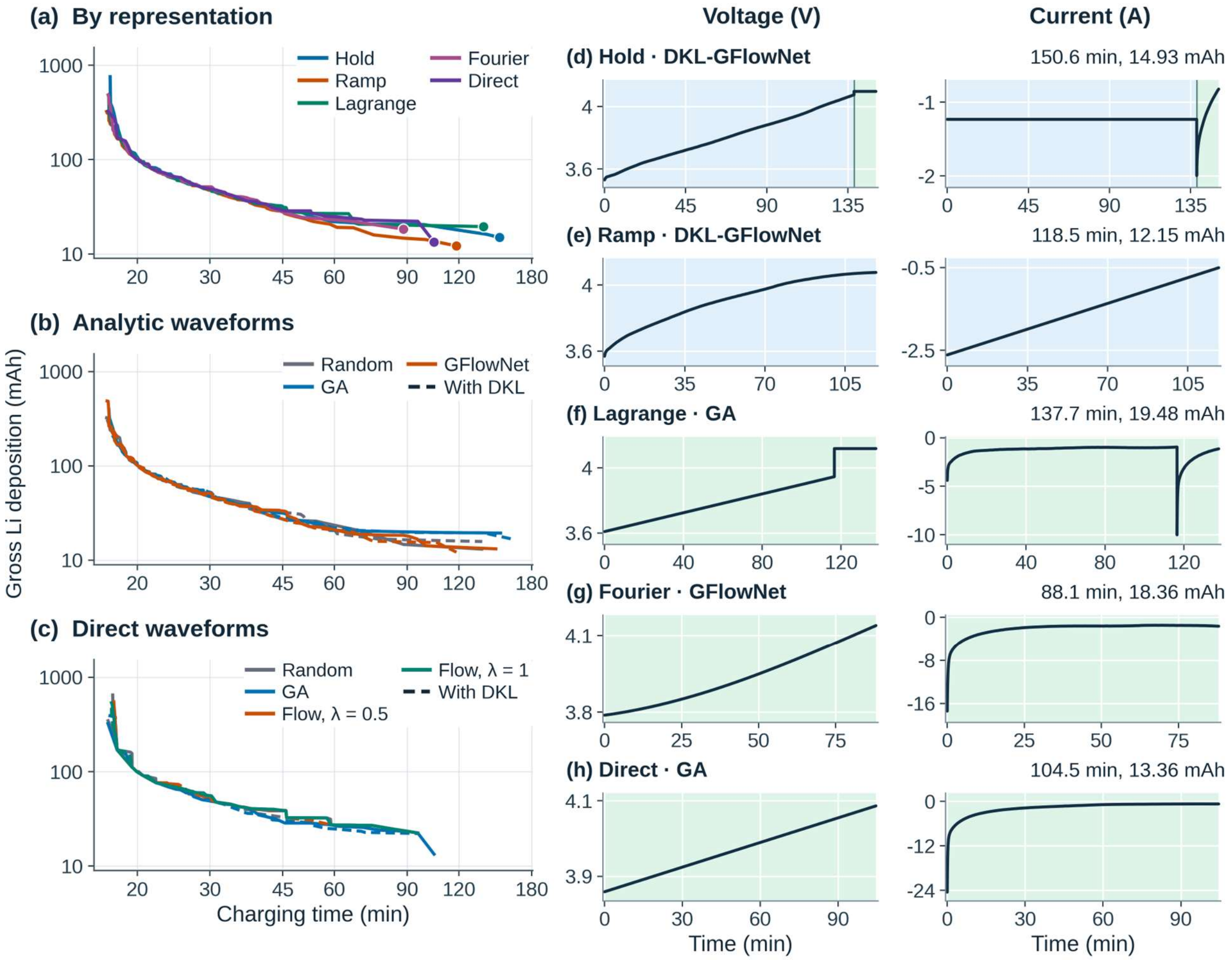

**Figure 7.** (a) Pareto fronts by representation. Circles mark the least gross deposition on each front. (b, c) Fronts by method for the four analytic grammars pooled together and for direct waveforms, respectively. All include three seeds and their initial designs. Dashed lines indicate DKL selection. (d–h) Voltage and current for the circled protocols up to 80% SOC. Blue denotes current control and green voltage control. Negative current denotes charging. Axis ranges vary by row.

## 9. Discussion

When only a few experiments are possible, the choice of grammar can determine whether a useful protocol is found. The performance of simple ramps illustrates why.

### 9.1 The role of representation in finding simple ramps

A linear ramp can be represented exactly in three of the four analytic grammars. In the ramp grammar, every choice of two endpoints defines a straight line. In the Lagrange grammar, all nodal values must lie on that line. In the Fourier grammar, the harmonic amplitudes must vanish. The same physical waveform therefore occupies a different place in each search space. Changing one endpoint in the ramp grammar preserves linearity. Changing one interior node of a Lagrange polynomial generally introduces curvature.

This distinction helps explain why a more flexible representation can be less effective within a finite budget. The three grammars can share the same linear starting waveforms, yet a simple edit changes what the search explores next. The predominance of a single executed step on the pooled front further suggests that choosing the shape of a step deserves at least as much attention as deciding how many steps to allow. The comparison with direct editing is less controlled because the initial designs and available edits also differ.

The method still matters. Genetic search often explored slower charges with little deposition, while balanced flow generation produced more completed charges. DKL changed which proposals reached the simulator. Yet the ramp with the least gross deposition came from one of the two random draws in a DKL-GFlowNet batch (Figure 1 and Section S6). The generator proposed it, and the exploratory part of the selection rule gave it a chance to be evaluated. Attributing that discovery to the surrogate ranking alone would miss how the search worked.

## 9.2 From charging histories to physical hypotheses

For the voltage-controlled protocols in Figure 3, the Pareto front alone cannot establish whether lithium deposition depends more strongly on peak current or on the time spent above a current threshold. The simulated electrode states can help interpret a response. An experimentally accessible predictor, however, must be specified in terms of quantities available during a charge. Here we consider hypotheses expressed entirely through the voltage and current histories.

A model of deposition could depend on peak current, accumulated exposure above a threshold, the number of threshold crossings or exposure weighted by elapsed time. These hypotheses can make similar predictions in an optimization archive because amplitude, duration and charge progress often vary together. A useful test would compare two waveforms with similar peak currents and different times above threshold, then reverse which feature is held fixed.

A subsequent search could select protocols for which the competing hypotheses predict different outcomes. Comparing the resulting data with the present archive would show what is gained by designing experiments specifically for hypothesis discrimination. Distinguishing between physical hypotheses and finding protocols that minimize deposition are separate objectives.

## 9.3 Implications for experimental studies

For a new cell chemistry, the first decision is which protocols to try before enough observations exist to guide the search. Within the cell’s operating limits, one could vary when the current peaks, how quickly it tapers and when control switches to voltage. A conventional protocol would give a reference for comparing completion and deposition at similar charging times.

When only a few additional batches are available, the choice of method depends on what each experiment must deliver. DKL-guided selection from random ramps gave the largest initial gain in mean time–deposition hypervolume among the analytic searches. After 24 initial trials per seed, three batches of six raised the mean from 0.558 to 0.631, or 74.3% of the gain observed by generation 40. Yet only 29 of the 54 new simulations across three seeds reached 80% SOC. With the same ramp grammar, GFlowNet with uniform selection yielded 47 completions and a smaller mean hypervolume of 0.595. An experimenter who needs each completed charge for a subsequent measurement may prefer the latter strategy.

After 40 generations, ramp DKL-GFlowNet gave the largest mean hypervolume among the analytic searches (0.687, compared with 0.656 for ramp DKL-Random). This suggests starting with random proposals and switching to a learned generator when successive batches add little to the front. We tested the two strategies separately. Evaluating a switch would require comparing it with both fixed strategies at the same total budget, including initialization and unsuccessful trials.

For a related cell, the most useful starting point may be a small set of protocols from the earlier search. In a retrospective analysis, six ramps selected from each completed DKL-GFlowNet archive retained, on average, 98.4% of its time–deposition hypervolume (Section S3.4). Finding those six ramps required the completed search. Their value on a new cell would lie in testing whether the ordering of fast, intermediate and low-deposition protocols survives a change in chemistry, temperature or aging state.

One could first screen the ramps against the new operating limits, then compare them with a standard protocol and a few independently chosen waveforms. If the ordering persists but deposition shifts systematically, the earlier protocols could seed the search while the surrogate is recalibrated. If the ordering reverses, one could retain the ramp grammar and relearn which edits are productive. The number of new trials required to reach a common coverage target would measure the benefit of transfer relative to starting from scratch.

## 10. Conclusions

We formulated process discovery as a search over predefined sequences of processing steps. In a lithium-ion cell model, we varied the sequence, duration, control mode and shape of the steps and stopped each successful charge at 80% SOC. Separating the representation of a protocol from the way it was proposed and selected allowed us to compare four analytic grammars and six search methods. We also tested direct edits to sampled waveforms.

The choice of grammar accounted for about half the variation in final coverage of the charging time–gross deposition trade-off. The search method accounted for about one eighth. A ramp that tapered the charging current gave the least gross deposition, although the Lagrange and Fourier grammars could represent the same ramp exactly. For dead lithium and exposure, grammar and method had comparable effects on coverage. The practical value of a grammar lies in how readily its allowed edits lead to useful protocols for the physical objective at hand.

Before applying these results to cells, the search should be repeated with cell-specific electrical and thermal limits and tested experimentally against conventional charging. A first step would be to test whether a small set of ramps remains informative when the chemistry or temperature changes. More generally, the same approach could be used to compare ways of describing a heat treatment, a deposition sequence or a switching protocol. In each case, the practical aim is to identify the processing steps that make promising trajectories accessible within the available experimental budget.

## Data and code availability

The simulation notebooks, model configuration, evaluation ledgers, generation statistics and trajectory archives are available in PYBAMM_Optimization (https://github.com/SergeiVKalinin/PYBAMM_Optimization). Run identifiers and provenance are given in Supplementary Section S6.

## AI use

The author used ChatGPT (OpenAI) to help search the literature, develop simulation and analysis code, prepare figures, and draft and edit the manuscript. The author takes responsibility for the analysis, interpretation and conclusions.

## Acknowledgements

S.V.K. acknowledges support from the U.S. Department of Energy, Office of Science, Basic Energy Sciences, under Award No. DE-SC0026253, “Deciphering Electrochemical Transformation Pathways on the Nanometer Scale: Advancing Fundamental Discovery for Material Innovation.”

# Supplementary materials

Sections S1–S3 describe the cell model, the waveform representations and the search algorithms. Sections S4 and S5 report the results for analytic grammars and directly sampled waveforms, respectively. Sections S6 and S7 identify the archived data and outline the checks needed before experimental validation.

## S1. Cell model, calibration and plating measures

We simulated the cell in PyBaMM 26.3.0 using the Doyle–Fuller–Newman (DFN) porous-electrode model [79, 80]. The applied waveform drives changes in solid-state diffusion, electrolyte transport, electric potentials and local reaction rates throughout the cell. Lithium can deposit as metal on the negative electrode. We used the OKane2022 parameter set and the partially reversible plating model from the degradation framework of O’Kane and co-workers [81].

We held the temperature at 298.15 K and retained the initial resistance of the solid electrolyte interphase (SEI). To isolate the effect of the waveform on partially reversible plating, we kept the SEI constant and disabled particle mechanics, cracking, loss of active material and changes in porosity due to plating or SEI growth. Both electrodes remained coupled through the electrolyte. The resulting plating metrics quantify specific effects of the charging protocol. They cannot establish capacity fade, total cell damage or the probability of safe operation.

We calculated SOC from the volume-averaged lithium concentration in the negative electrode, $\overline{c}_n(t)$. Two simulations of a fresh cell at nominal states of charge of 0.2 and 0.8 gave $c_{20} = 6811.759$ and $c_{80} = 24243.374$ mol $\text{m}^{-3}$, respectively. The corresponding open-circuit voltages were 3.48551 and 4.03873 V. We used the calibrated relation

$$s(t) = 0.20 + 0.60\frac{\overline{c}_n(t)-c_{20}}{c_{80}-c_{20}}. \tag{S1}$$

The stopping event is $c_{80} - \overline{c}_n(t) = 0$. This definition tracks lithium incorporated into the electrode. Integrating terminal current would also count charge consumed by side reactions. Other cell states and parameter sets may require recalibration.

Each step inherits the complete model state, including concentration gradients and the effects of earlier reactions. We integrate within each step to avoid averaging across discontinuous commands. We used 20 mesh points in each configured domain, retained output every 2 s and included the event endpoint. The solver used relative and absolute tolerances of $10^{-6}$ and $10^{-8}$, respectively. It chose its internal integration steps independently of the output interval.

The nominal command parameters range from −15 to 0 A for current and from 3.4 to 5.0 V for voltage. PyBaMM assigns a negative sign to charging current. Higher-order waveforms can exceed the ranges of their coefficients between control points. We clip the voltage command pointwise at 5 V. During current control, the simulation stops if the terminal voltage reaches that ceiling. The model specifies a lower cutoff of 2.5 V, but the simulator does not enforce it as a lower bound on every voltage command.

We apply no additional pointwise limit to analytic current commands, so the imposed current can fall outside the range of −15 to 0 A. Under voltage control, the cell response can likewise exceed 15 A in magnitude. We recorded whether each simulated trajectory stayed within a diagnostic window of 3.4–4.2 V and an absolute current of at most 15 A. We used this window for retrospective screening only. A protocol could therefore reach the target in simulation while exceeding practical operating limits.

For each segment, we integrated the deposition rate over space and then over time using the trapezoidal rule for the time integral. We computed the lithium inventories from the stored fields and took the largest sampled value, including event endpoints, as the peak inventory. Both peak inventory and the increase in dead lithium have a lower bound of zero in the code. Neither bound affected the positive values recorded for successful charges. We also recorded net deposition, final inventory, jumps at segment boundaries and diagnostic signals. Failure penalties enter only the search utility and never replace missing physical values.

With constant SEI, the first-order rate constant for conversion of active to dead lithium is $10^{-6}$ $s^{-1}$, or $6.0 \times 10^{-5}$ $min^{-1}$ [81]. We compared the increase in the model’s dead-lithium inventory with the product of this rate constant and the exposure calculated by trapezoidal integration. Across all 14,078 successful simulations, the largest relative discrepancy was below 0.004%.

## S2. Waveform grammars, initialization and genetic operations

The earlier FULL run used degree $q = 5$. The present HEAVY run used degree seven, giving eight nodal values per segment. These values specify the command at known times, avoiding the scaling problems of high-order monomial coefficients. A polynomial can overshoot the range of its nodal values. We therefore store both the raw and applied commands.

For the full phase interval, the harmonic terms vanish at both endpoints. The coefficients $c_0$ and $c_1$ specify those endpoints even after a restriction, when the executed step may start and end elsewhere. Six harmonic pairs give fourteen shape coefficients per step. We initialized the harmonic amplitudes within ±20% of the corresponding command range. Both the phase span and the step duration determine the physical frequencies. A high harmonic order can therefore produce few oscillations over a short phase interval.

The genotype specifies the control mode, duration and shape of each processing step. The choice of grammar and, where applicable, polynomial or harmonic order remains fixed throughout a campaign. A proposed protocol can contain up to twelve steps, each lasting at least 60 s, with a total duration of at most 10,800 s. A hold, ramp, Lagrange or Fourier segment has one, two, eight or fourteen nominal shape coefficients, respectively. These counts exclude duration, mode and Fourier phase.

Random sampling first chooses the number of segments and the total duration. After reserving the minimum duration for each segment, it divides the remaining time among segments using a Dirichlet draw. It then samples the modes and coefficients from their allowed ranges. All three generators use the same grammar and time horizon within a comparison, but they assign different probabilities to the possible programs.

Insertion, extension and deletion change the length of the program. Reordering changes the state at which each step begins. Splitting preserves the command exactly before any duration adjustment. Merging steps in the same mode usually requires an approximation, whose error we record. Compatible Fourier segments from a common phase interval can be rejoined exactly.

Block crossover joins the initial steps of one parent to the final steps of another. A crossover within a step retains the required parts of the two segments on either side of the join by exact restriction. Coefficient crossover transfers selected shape parameters between segments of the same family and control mode. The first two operations transfer portions of a waveform, whereas the third transfers parameters. Each offspring selected for simulation receives its own simulated outcome.

For each parent, the genetic algorithm selects the program with the highest scalar utility among three eligible entries drawn from the archive. When successful programs are available, they form the parent pool, with a 10% probability of drawing from incomplete programs to maintain exploration. With probability 15%, the generator proposes an independent random program. Otherwise, it attempts crossover with probability 0.70. It always mutates a copied parent and mutates a crossover product with probability 0.85. These probabilities govern proposal generation. The composition of the simulated batch also depends on how candidates are selected.

For each seed, we initialized every search with 24 protocols drawn from 12 templates, each starting once under current control and once under voltage control. The ramp, Lagrange and Fourier grammars encode the continuous piecewise-linear templates exactly and therefore share their simulations. The hold grammar approximates the same templates by staircases, which we simulated separately. Reusing the two sets of 24 simulations limited the total to 48 per seed across all grammars and methods.

The templates include high and moderate constant levels, early and late rises and falls, initial and delayed pulses, alternating peaks, and combinations of rises, holds and tapers. They vary both the timing and the order of processing steps without assuming which features will favor rapid charging or low deposition. All methods within a grammar and seed start from the same simulation results.

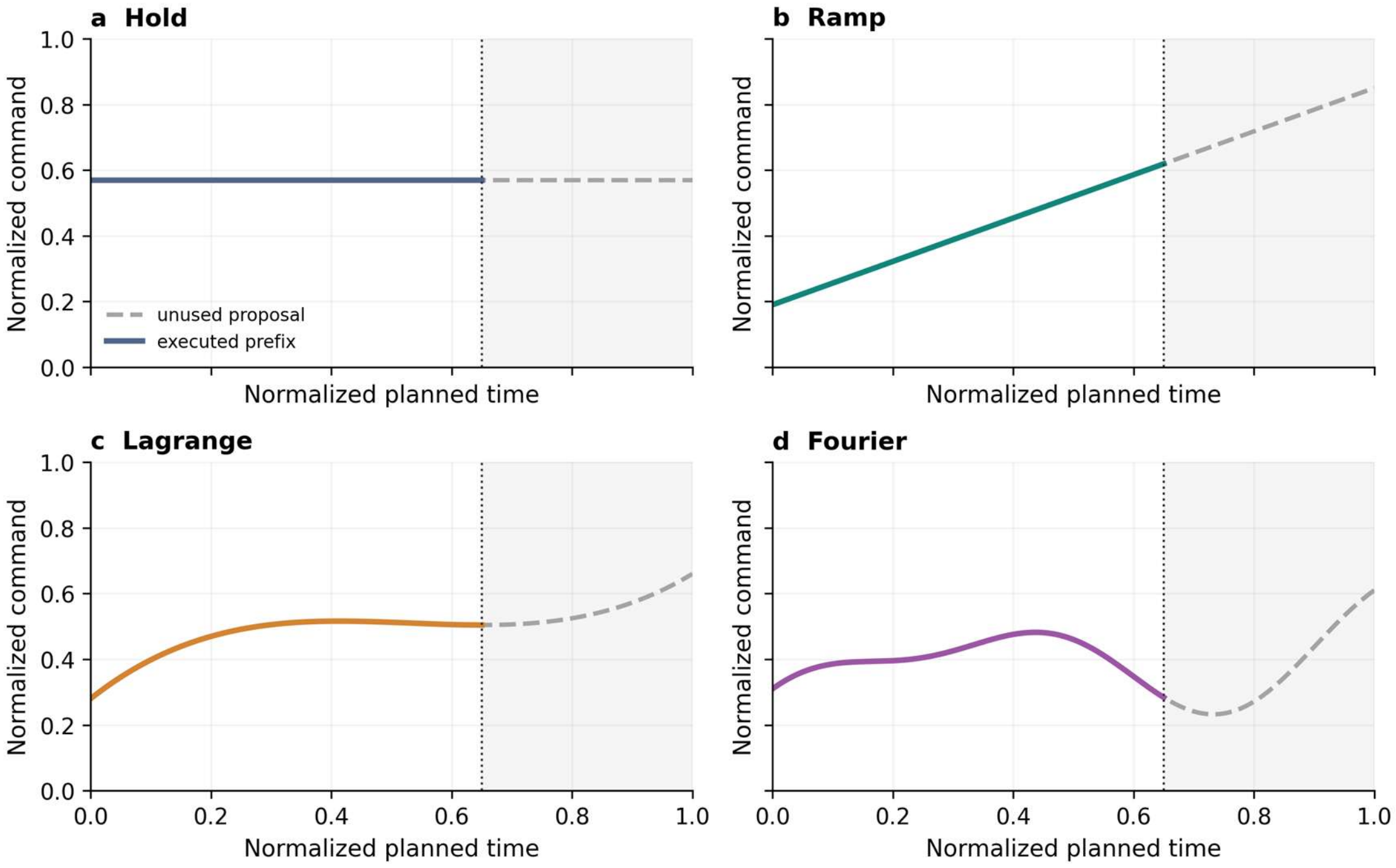

**Figure S1.** Shortening a processing step without changing the retained command. The four examples show (a) a hold, (b) a ramp, (c) a Lagrange polynomial and (d) a Fourier segment with an adjustable phase interval. Colored curves show the part executed before the target event and gray dashes show the unused portion. A hold changes duration, a ramp acquires a new endpoint, a polynomial is sampled at new nodes and a Fourier segment retains its coefficients over a shorter phase interval. The normalized waveforms are schematic.

# S3. Generation, selection and evaluation

## S3.1 Utility and penalties for incomplete trials

All six analytic methods use the same criterion for completion and the same utility for a successful trial. For charging time $t$ in minutes and gross deposition $D$ in mAh, this utility is

$$r(p) = -\frac{t_{80}(p)}{180} - \log\left(1 + \frac{D_{\mathrm{gross}}(p)}{50}\right). \tag{S2}$$

Both terms are dimensionless and have unit weight. The natural logarithm limits the influence of extreme deposition values while preserving their ordering. The time scale of 180 min is the maximum program duration. The deposition scale of 50 mAh sets the relative contribution of deposition to the utility and has no safety interpretation. Exponentiating the utility gives the positive GFlowNet reward in Eq. (14) for $\lambda = 0.5$ and unit flow weighting. This utility favors some trade-offs over others, so the generator need not sample the Pareto front uniformly. We construct each front from the original simulated quantities.

For an unsuccessful trial, the penalty depends on how the trial ended and on the fraction of the required charge delivered, $q_s = \mathrm{clip}[(s_{\mathrm{end}} - 0.2)/0.6,0,1]$. An incomplete trial, including one that exhausts the waveform, receives $-10 - (1 - q_s)$. A numerical failure receives $-20 - (1 - q_s)$. A completed trial missing a required measurement receives −20. These penalties guide the search toward protocols likely to complete. We never assign a fictitious deposition value to a failed simulation.

## S3.2 Deep kernel learning and acquisition

The DKL model receives only information available before the simulation. For each proposed segment, the input contains a presence indicator, two control-mode indicators, the normalized planned duration, 17 samples of the normalized raw command and 17 samples of the applied command. We fill unused segment positions with zeros and append the normalized total duration. With twelve segment positions the input vector has 457 components. The control-mode indicators preserve the distinction between current and voltage. Only previous simulations can supply the outcomes used for training, such as the state of charge reached, lithium deposition and actual stopping time.

Each DKL regression uses a fully connected encoder with a hidden layer of 32 units, tanh activations and four output coordinates. The squared-exponential Gaussian process kernel in Eq. (12) acts on these four coordinates.

We standardized the targets and jointly fitted the network weights and Gaussian process hyperparameters in 60 Adam steps per fit, minimizing the exact negative log marginal likelihood with numerical stabilization. The predictive uncertainty is conditional on the fitted weights and hyperparameters. It excludes uncertainty in those estimates.

A single regression can smooth over the large jump in utility between a successful simulation and a numerical failure. When enough successful trials are available, we fit separate regressions for normalized time and log-transformed gross deposition among successes, and a third regression for the binary completion label. We subtract 0.5 from the latter prediction, divide by the larger of the predicted standard deviation and 0.08, apply the standard normal cumulative distribution function and clip the result to [0.001, 0.999]. If all previous trials succeeded, we set the completion score to one. This score serves as a ranking heuristic. Let $\hat{p}$ denote the score, $\mu_c$ and $\sigma_c^2$ the predicted mean and variance of utility conditional on completion, and $r_f$ the empirical mean utility of unsuccessful trials. The resulting mixture has estimated mean and variance

$$\mu = \hat{p}\mu_c + (1 - \hat{p})r_f, \tag{S3a}$$

$$\sigma^2 = \hat{p}\sigma_c^2 + \hat{p}(1 - \hat{p})\left(\mu_c - r_f\right)^2. \tag{S3b}$$

We add the time and log-deposition contributions to conditional variance, neglecting their covariance. We rank the candidates by $A(p) = \mu(p) + \beta\sigma(p)$ with $\beta = 1$ [44]. The batch contains the top four candidates and two uniform draws from the remainder. With too few successes to train the separate models, DKL can fit the scalar utility directly. If fitting or prediction fails, the algorithm records the failure and selects the batch uniformly. Section S4.3 reports the errors of predictions made before simulation.

### S3.3 Constructing protocols with a GFlowNet

To construct each processing step, the policy selects its control mode, a duration within the remaining time horizon, the shape coefficients and, when applicable, the Fourier phase interval. After the first step, the policy can stop or append another step as long as the program stays within the limits on segment count and duration. Each ordered program has a unique construction path. For each continuous choice, the policy selects one of 12 bins in the normalized range and draws a value uniformly within that bin. This preserves continuous variation in durations and coefficients even though the policy learns discrete bin probabilities.

The reference policy $P_0$ chooses discrete actions uniformly and samples continuous values uniformly over their normalized intervals. The learned policy $P_\eta$ adjusts the bin probabilities while retaining a uniform density within each bin. The target density relative to the reference measure is proportional to $\exp\left(\beta_f r(p)\right)$, with $\beta_f = 1$ in the reported searches. This definition applies to proposed programs. Two programs that differ only after the target event produce identical executed waveforms but remain distinct proposals.

In the analytic grammars, each completed program has a unique path back through its successive prefixes, giving a backward probability of one. The within-bin densities of the learned and reference policies cancel in their ratio, leaving the ratio of the bin probabilities for continuous actions. Equation (13) gives the trajectory-balance loss [74] for the construction path $\tau$.

We fit the normalizing constant $Z$ and the policy weights by minimizing the mean loss over replayed proposals. Each proposal receives equal weight regardless of length. A multilayer network uses a padded sequence of previous actions as input. Each generation uses 35 Adam updates with learning rate 0.003. During sampling, the reference distribution enters the mixture with weight 0.12. Replay preserves the exact action sequence that generated the original proposal. Substituting the executed portion would generally change both the path and the reference density.

A finite trajectory-balance loss alone cannot establish convergence to the target distribution. Replay contains rewards only for programs selected for simulation, and DKL influences which programs enter that set. We therefore assess the policy by the fraction of simulations reaching the target and the coverage of the resulting Pareto front.

### S3.4 Simulation budgets and measures of search performance

The archived V4 HEAVY run used seeds 42, 12345 and 67890. Four grammars, six search methods and three seeds yielded 72 searches, each with 40 generations of 96 proposals and six simulations. The earlier single-seed FULL run used $4 \times 6 \times 20 \times 6 = 2880$ new simulations. The present searches generated 276,480 new proposals, of which 17,280 (6.25%) were simulated. Adding 144 distinct starting simulations gives 17,424 candidate simulations. Counting shared starting protocols separately in each search gives 19,008 history entries. We count each distinct initial simulation once in pooled analyses. A multistep protocol can require several solver calls. Calibration and validation runs are excluded from the candidate count.

Table S1 summarizes the search settings. The recorded wall time was 51,283 s (14.25 h), including 46,487 s summed over candidate simulations. The cost of training and other overheads depends on the implementation and hardware, so matching the number of simulations does not necessarily match computing time. The earlier FULL run also differed in the number of seeds and generations, the maximum segment count, the basis order and the initial design. Its comparison with the present study cannot isolate any one of those factors.

Table S1. Settings for the four analytic grammars.

| Component | Value |
| --- | --- |
| Model and initial state | DFN, OKane2022, 298.15 K; calibrated 20% to 80% charge state |
| Representation | Holds, ramps, degree-seven Lagrange, six Fourier harmonic pairs |
| Proposed duration limits | 60 s minimum per segment, 180 min maximum total |
| Maximum operations | 12 typed current/voltage segments |
| Command parameter domains | Current −15 to 0 A; nominal voltage 3.4–5.0 V |
| Experimental conditions | Three seeds (42, 12345, 67890), 24 anchors per representation group/seed, 40 generations |
| Proposal and evaluation budget | 96 proposed and 6 evaluated per generation per campaign |
| Algorithms | Random, GA, GFlowNet, each with or without DKL |
| Physical records | 17,424 distinct candidate attempts, 10,538 target-reaching |
| Logged proposals | 276,480 (17,280 selected); 144 initial attempts separate |
| Gross-risk objective scales | 180 min and 50 mAh (utility), 180 min and 100 mAh (HV reference) |

For each of the four plating metrics, we construct a separate Pareto front from the protocols that reached the target. A protocol is dominated if another takes no longer and has no higher value of the chosen metric, with a strict improvement in at least one quantity.

To quantify coverage, we divide the area dominated by the front inside a fixed reference rectangle by the area of that rectangle. The time reference is 180 min for all four fronts. The other reference is 100 mAh for gross deposition and peak inventory, 1 mAh for dead lithium and 10,000 mAh min for exposure. These fixed limits make coverage comparable across campaigns for a given metric. Points outside the rectangle add no area, so a very fast charge with high deposition can extend the observed front without increasing its hypervolume. We plot all fronts in their original physical units.

For each method, the distributions at a given generation pool the new simulations across four grammars and three seeds. We count all attempts for completion and only successful charges for the physical summaries. The three seeds provide the independent replicates. The range across seeds describes variability and is not a confidence interval.

We quantified how much of the observed variation in coverage was associated with grammar and with search method. For each of the 72 searches we took two summaries, the final hypervolume and the arithmetic mean of the 41 cumulative hypervolumes from initialization through generation 40. For each summary, we calculated the total sum of squared deviations of the 72 values from their grand mean. For the grammar contribution, we replaced each value by the mean for its grammar, summed the squared deviations of these means from the grand mean over the 72 entries and divided by the original total. We repeated the calculation using the six method means. These percentages describe the two marginal contributions in a balanced design. Variation among seeds and interactions between factors remain outside these contributions.

To assess early progress (Section 9.3), we averaged time–deposition hypervolume across seeds at initialization and at generations 3 and 40. We divided the gain by generation 3 by the gain by generation 40. The early completion counts use the first 18 new trials per seed. For the retrospective transfer comparison, we sorted each final ramp DKL-GFlowNet front by increasing time within the reference rectangle. Dynamic programming selected the six points with the greatest joint dominated area. For each possible last point and subset size, we retained the largest area attainable up to that point. Each additional point contributed the strip between successive times at the preceding point’s deposition level. We closed the last strip at 180 min and averaged the ratio of the selected area to the area of the entire front over three seeds.

We counted current- and voltage-controlled segments, changes of control mode and nominal shape coefficients in both the proposed and the executed programs. Coefficient counts exclude duration and phase. After the search, we estimated the effective polynomial order and the number of active harmonic pairs using a 1% tolerance. The search held the nominal orders fixed.

## S4. Detailed results for the analytic grammars

### S4.1 Completion, failures and plating outcomes

Of the 17,424 distinct candidate simulations, 10,538 reached the calibrated target (60.48%). Numerical failures accounted for 3,902 cases (22.39%). In another 2,085 cases (11.97%) the waveform ended before the cell reached the target. The voltage ceiling stopped 775 simulations (4.45%) and other model events stopped 124 (0.71%). Of the 144 shared initial protocols, 92 reached the target. Among the 17,280 new simulations, 10,446 reached it (60.45%). We report completion separately because partially charged cells offer no direct comparison of time and deposition at the target state.

Table S2 compares completion rates for new simulations, pooled over four grammars and three seeds. With uniform and DKL-guided selection, respectively, the completion rates were 37.40% and 44.83% for random sampling, 58.09% and 62.01% for GA, and 80.14% and 80.24% for GFlowNet. The largest differences arose between generators. These fractions describe outcomes under the particular simulation budget and seeds used here.

Table S2. Outcomes of 2,880 new simulations per method, including 720 per grammar across three seeds. The count gives the number reaching 80% SOC. Means refer to these successful trials.

| Method | Count | Success (%) | Time (min) | Gross (mAh) | Peak (mAh) | Dead (mAh) |
| --- | ---: | ---: | ---: | ---: | ---: | ---: |
| Random | 1077 | 37.40 | 32.36 | 350.27 | 307.07 | 0.173 |
| DKL-Random | 1291 | 44.83 | 33.32 | 338.49 | 297.34 | 0.163 |
| GA | 1673 | 58.09 | 44.22 | 113.42 | 104.10 | 0.073 |
| DKL-GA | 1786 | 62.01 | 45.89 | 82.14 | 75.76 | 0.063 |
| GFlowNet | 2308 | 80.14 | 34.37 | 175.70 | 167.66 | 0.078 |
| DKL-GFlowNet | 2311 | 80.24 | 35.41 | 197.22 | 186.80 | 0.100 |

Among new simulations, numerical failures occurred 1,458 times for Random, 1,237 for DKL-Random, 394 for GA, 300 for DKL-GA, 244 for GFlowNet and 233 for DKL-GFlowNet. Adaptive generation reduced the fraction of simulations lost to numerical failure. Successful numerical integration alone cannot establish whether a protocol is safe for a real cell.

Figure 4a shows how completion varied with both grammar and method. GFlowNet with holds had the highest completion rate, 636/720 (88.33%), followed by DKL-GFlowNet with holds at 631/720 (87.64%). With Lagrange segments, the same methods completed 621 and 626 new charges, respectively. Both completed fewer charges with Fourier segments. Across all methods, the completion rates for the ramp, Lagrange, hold and Fourier grammars were 65.16%, 64.38%, 62.06% and 50.21%, respectively. The proposed durations, control modes and normalized amplitudes also varied across grammars, so segment complexity alone cannot explain these differences.

The method that completed the most charges did not necessarily minimize deposition. Among successful charges, DKL-GA gave a mean gross deposition of 82.14 mAh and a mean charging time of 45.89 min, compared with 350.27 mAh and 32.36 min for Random (Table S2). The GFlowNet methods completed more charges but also produced more fast charges with high deposition than the genetic methods. DKL selection reduced mean deposition for Random and GA and increased it for GFlowNet. Since a method can lower its mean deposition by favoring slower charges, we compare the Pareto fronts at fixed time budgets below.

## S4.2 Plating at fixed charging times

The two extremes of the pooled time–deposition front came from different ramps. The fastest, found by Random, reached the target in 16.862 min with 323.105 mAh of gross deposition. The ramp with the least deposition, found in the DKL-GFlowNet campaign, deposited 12.152 mAh in 118.466 min. Across the pooled archive, the lowest peak metallic lithium inventory was 10.532 mAh. A different ramp, found by GA, minimized both the increase in dead lithium (0.02167 mAh) and exposure (361.11 mAh min). These metrics capture different aspects of partially reversible plating.

Table S3 gives the lowest observed value of each plating metric for a series of charging deadlines. Allowing 20 min yielded a minimum gross deposition of 102.93 mAh. Extending the deadline to 30 min reduced this to 47.31 mAh, and allowing 60 min reduced it to 20.71 mAh. The same ramp set the minimum of 12.15 mAh at both 120 and 180 min.

Within 30 min, the best initial protocol deposited 58.35 mAh. The final value of 47.31 mAh represents an 18.9% reduction. At 45 min, the reduction was 22.3% (36.39 to 28.27 mAh), and at 180 min it was 58.0% (28.91 to 12.15 mAh). These comparisons quantify the gain over the shared initial design. The global optimum remains unknown.

Table S3. Smallest simulated value of each plating measure among successful protocols within each time budget. Different columns may select different protocols.

| Time budget (min) | Initial gross (mAh) | Final gross (mAh) | Peak (mAh) | Dead (mAh) | Exposure (mAh min) |
| --- | ---: | ---: | ---: | ---: | ---: |
| 20 | 123.87 | 102.93 | 102.88 | 0.039 | 657.18 |
| 25 | 82.74 | 60.29 | 60.24 | 0.030 | 493.96 |
| 30 | 58.35 | 47.31 | 47.26 | 0.027 | 455.24 |
| 45 | 36.39 | 28.27 | 25.53 | 0.024 | 403.11 |
| 60 | 31.42 | 20.71 | 18.51 | 0.023 | 385.35 |
| 90 | 28.91 | 14.68 | 13.89 | 0.022 | 372.08 |
| 120 | 28.91 | 12.15 | 10.53 | 0.022 | 361.11 |
| 180 | 28.91 | 12.15 | 10.53 | 0.022 | 361.11 |

Ramps accounted for both extremes and much of the interior of the pooled time–deposition front. Lagrange and Fourier segments contributed additional trade-offs, and holds provided simple protocols with low deposition. Both higher-order grammars can represent ramps exactly, yet neither yielded the lowest deposition under the available budget. In the earlier single-seed FULL run, the ramp with the least deposition gave 12.84 mAh in 147.24 min. The current minimum of 12.15 mAh in 118.47 min improves both quantities, but the search space and initial designs changed along with the budget.

### S4.3 Pareto coverage and prediction errors

Cumulative hypervolume measures how far each search extended the front beyond its initial coverage. Figure 4c–f shows the mean over four grammars and three seeds for each algorithm. For charging time and gross deposition, the initial mean was 0.55875. At generation 40 the means were 0.60237 for Random, 0.61249 for DKL-Random, 0.61995 for GA, 0.63500 for DKL-GA, 0.62784 for GFlowNet and 0.63520 for DKL-GFlowNet. The highest value for any single campaign was 0.69493 for DKL-GFlowNet with ramps (seed 42). Averaging over grammars within each seed gave overlapping ranges for DKL-GA (0.6254–0.6409) and DKL-GFlowNet (0.6307–0.6391). The small difference between their overall means provides little basis for choosing between them.

For peak inventory, DKL-GFlowNet had the highest mean hypervolume across the four grammars and three seeds (0.65019), closely followed by DKL-GA (0.64809). GFlowNet with uniform selection had the highest mean coverage for both dead lithium (0.88117) and exposure (0.86577). The corresponding initial values were already 0.87444 and 0.85664, leaving relatively little room for improvement within the reference rectangles.

The exposure reference of 10,000 mAh min corresponds to 0.60 mAh of dead lithium under the assumed kinetics, whereas the dead-lithium reference is 1 mAh. Different reference limits therefore give different normalized areas even when the two metrics rank programs almost identically. Comparing these areas across metrics cannot establish relative physical safety.

For each combination of grammar and DKL-guided method, the archive contains 720 predictions across three seeds, made before the selected waveforms were simulated. Across grammars, the root mean square error in predicted reward ranged from approximately 10.2 to 11.6 for DKL-Random, 6.4 to 7.4 for DKL-GA and 5.7 to 7.2 for DKL-GFlowNet. The large penalty for failure contributes to these errors. They describe prediction of the combined reward on adaptively selected candidates. They cannot establish accuracy for charging time or deposition alone, performance on an independent test set or calibration of predictive uncertainty.

### S4.4 Distribution of outcomes in successive generations

Figure S2 shows the distribution of charging times among new simulations that reached the target in each generation. Generation zero includes the 92 distinct successful initial protocols. Each subsequent generation contributes at most 72 successful charges per method across the four grammars and three seeds. These distributions can shift toward shorter or longer charging times even as the accumulated Pareto front improves.

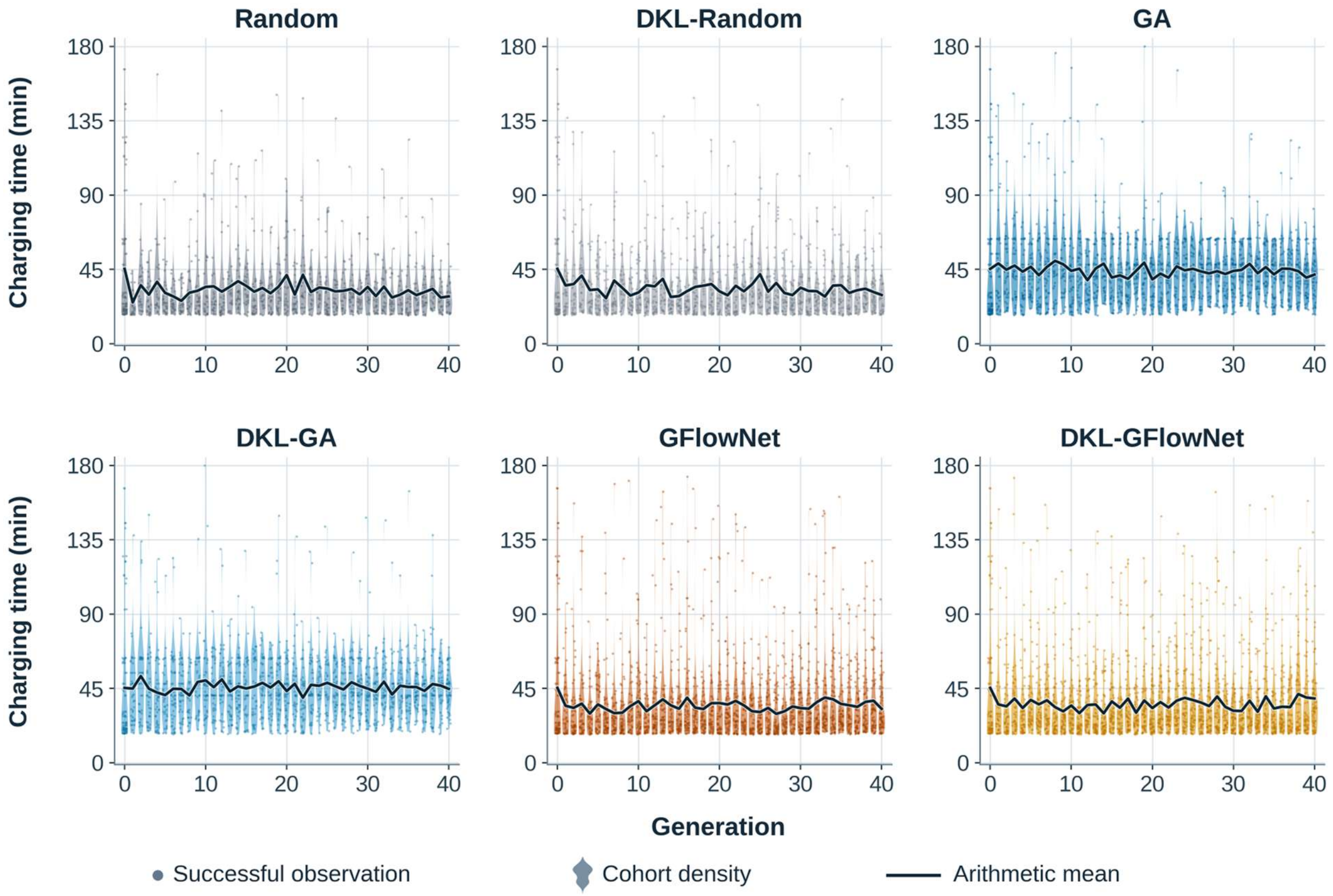

**Figure S2.** Charging times for all six methods. Each generation pools new successful trials across the four grammars and three seeds. The shared starting protocols that reached the target are counted once at generation zero. Points show individual trials and lines show arithmetic means. Violin densities require at least three finite observations with nonzero variation.

Mean charging time varied substantially from generation to generation for Random, which samples programs of different durations and contributes only successful charges to the distribution. For GA, mean charging time fell from 46.12 min in generations 1–10 to 44.04 min in generations 31–40. For DKL-GA, it changed little (45.51 to 45.49 min). GFlowNet produced shorter charges on average than GA, but its mean charging time increased from 33.36 to 35.86 min with uniform selection and from 35.15 to 36.22 min with DKL. No method consistently reduced mean charging time at every generation. The balanced utility rewards both speed and low deposition and penalizes incomplete charges.

The long upper tails of the deposition distributions pulled the means well above the medians (Figure S3). The mean and median were 350.27 and 171.25 mAh for Random and 338.49 and 166.59 mAh for DKL-Random. The medians for GA and DKL-GA were 40.28 and 36.76 mAh, respectively. The individual points show the extremes, while the violins show where most observations lie.

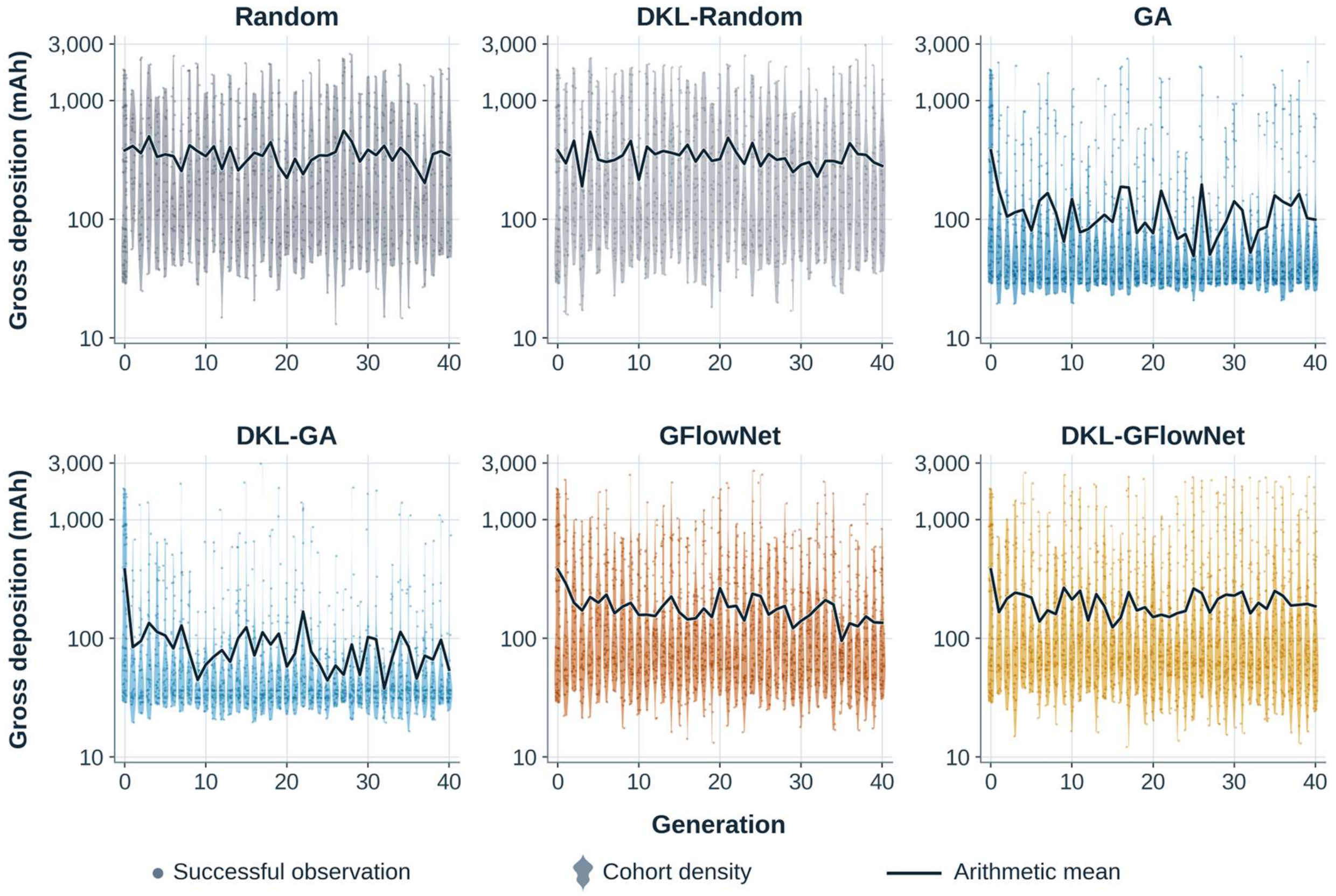

**Figure S3.** Gross lithium deposition for the same trials as in Figure S2. The vertical axis is logarithmic. Violin densities use log-transformed values, while the lines show arithmetic means calculated in mAh.

Between the same early and late generations, mean gross deposition for GFlowNet fell from 201.79 to 151.63 mAh as mean charging time increased. Mean deposition changed little for DKL-GFlowNet (202.26 to 202.12 mAh) and fell from 92.56 to 72.19 mAh for DKL-GA. Even when the mean worsens, the archive retains earlier discoveries.

## S4.5 Changes in waveform complexity

The search fixes the maximum number of segments and the nominal polynomial or harmonic order. The number, sequence and duration of the proposed steps can change, and the cell may reach the target before the final step. Among successful charges, the minimum gross deposition was 12.15 mAh for one executed segment, 14.93 mAh for two, 16.46 mAh for three, 19.49 mAh for four or five and 24.78 mAh for six or more.

Of the newly simulated programs with six to twelve proposed segments, 44% reached the target, compared with 61–68% of shorter programs. The pooled searches produced 6,238 successful trajectories with one executed segment but only 238 with six or more. The minima therefore reflect unequal opportunities to find a low-deposition solution at each segment count. They cannot establish the best performance attainable with a longer program.

Figure S4 tracks complexity among new successful charges. GFlowNet and DKL-GFlowNet proposed 3.411 and 3.405 segments on average but executed only 1.168 and 1.137, respectively. For GA and DKL-GA, the corresponding means were 3.390 and 2.920 proposed, and 2.363 and 2.140 executed. Random and DKL-Random proposed 5.762 and 4.904 segments and executed 2.340 and 2.112, respectively.

From the early to the late generations, the mean number of executed steps rose from 2.25 to 2.38 for GA and from 2.02 to 2.29 for DKL-GA. Both flow methods remained close to one executed step. The reward included no penalty for complexity.

For the hold, ramp, Lagrange and Fourier grammars, respectively, executed segments contained a mean of 1.99, 3.45, 12.94 and 23.53 nominal shape coefficients per protocol, compared with 4.30, 7.56, 27.32 and 48.45 in the original proposals. Among successful Lagrange protocols generated after initialization, the mean effective degree was 4.38 out of a nominal seven. Fourier protocols used an average of 4.33 active harmonic pairs out of six, with a mean executed phase span of about 0.421. A short phase interval, small harmonic amplitudes or truncation of a polynomial can all yield a simpler waveform than the number of coefficients suggests.

Parameter count describes the representation. Variation, extrema and frequency content describe the waveform. Implementing that waveform on an instrument raises separate questions about switching between control modes, timing and slew rates. Future searches could include implementation cost as an additional objective.

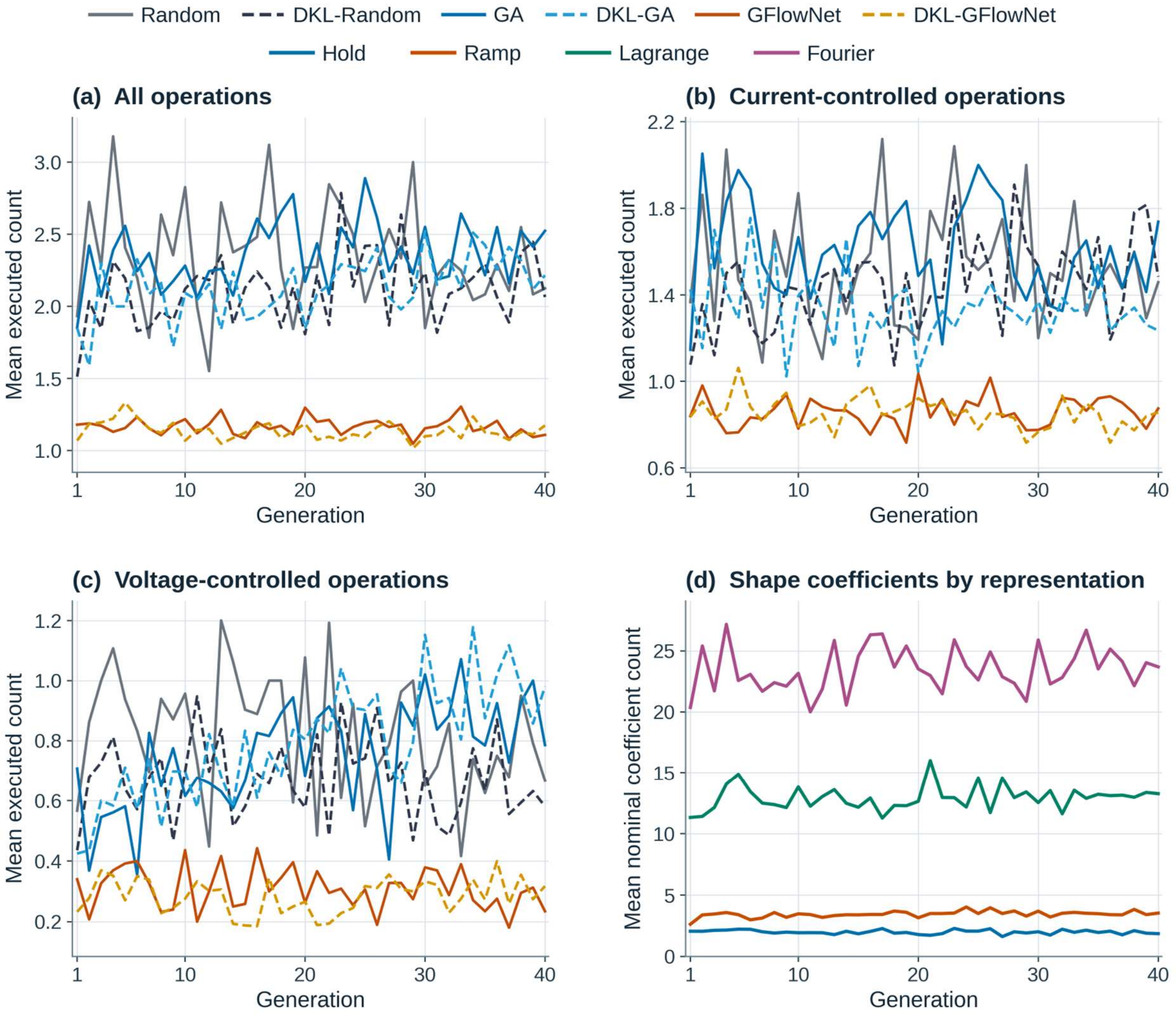

**Figure S4.** Waveform complexity by generation. For each method, panels (a–c) show the mean number of steps executed in total, under current control and under voltage control, respectively. Each mean pools new successful trials across grammars and seeds. Panel (d) compares the nominal numbers of shape coefficients in executed steps for each grammar, pooled over methods and seeds. These counts exclude phase and duration. Effective polynomial degree and active harmonic pairs are assessed separately.

### S4.6 Voltage and current histories of selected protocols

The three ramps in Figure S5 reach the same state of charge by different routes. The fastest voltage ramp produces a large initial current and substantial gross deposition. The intermediate protocol varies the imposed current in two steps, while the slowest uses a single declining current ramp and deposits far less lithium. Because some deposited lithium can be stripped again, cumulative deposition, peak inventory and the final amount of dead lithium describe different aspects of the cell response.

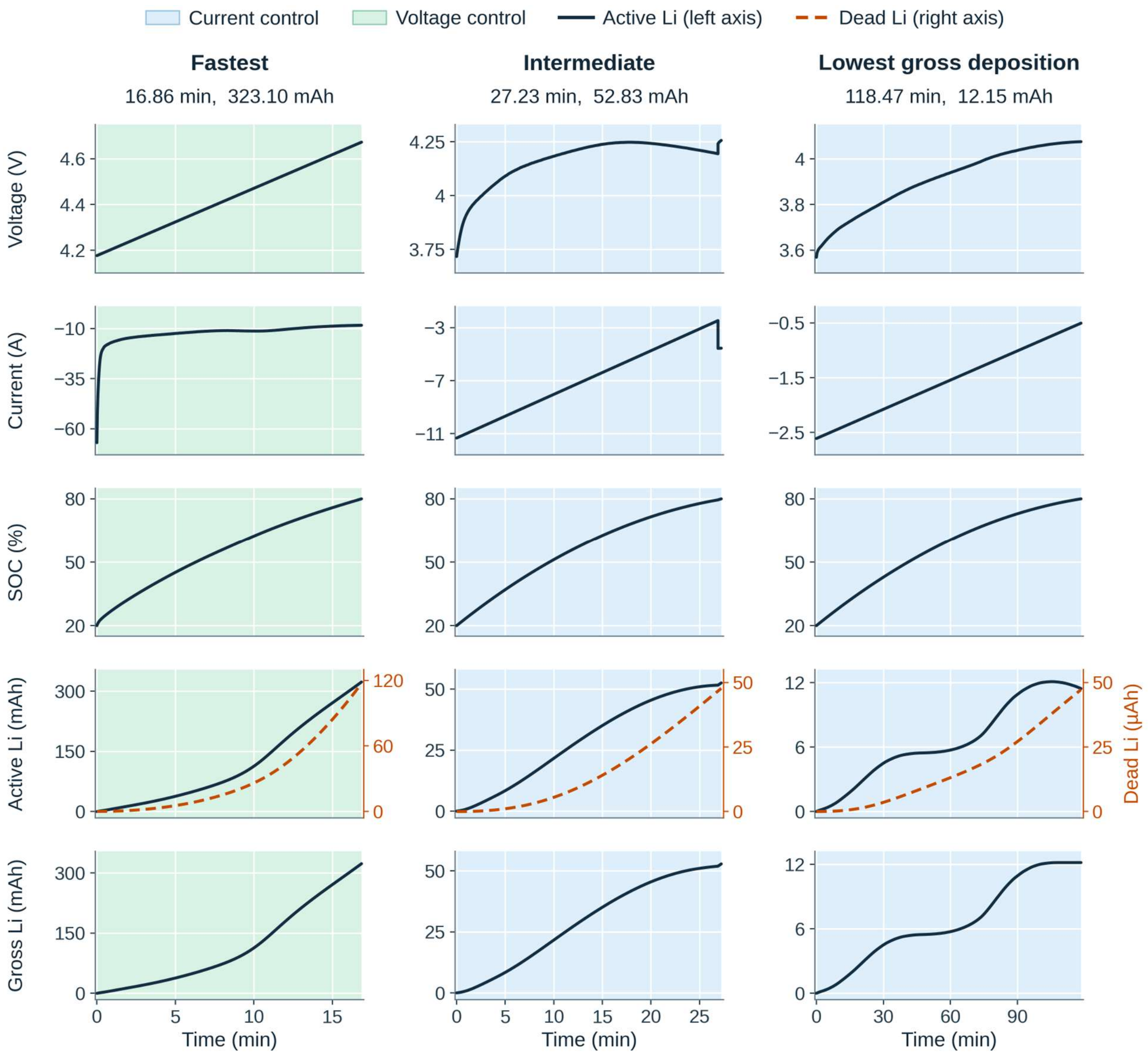

**Figure S5.** Simulated responses for the three ramp protocols in Figure 3. The rows show voltage, current, SOC, lithium inventories and cumulative gross deposition. The fourth row uses the left axis for active lithium (solid, mAh) and the right axis for dead lithium (dashed, µAh). Blue and green shading indicate current and voltage control, respectively. Negative current denotes charging. Each trace ends at 80% SOC.

The fastest ramp raises the voltage from approximately 4.176 to 4.673 V and reaches 80% SOC in 16.862 min. The peak sampled current magnitude is 66.92 A. The nominal command range of −15 to 0 A applies to current control and places no bound on the current drawn under voltage control. The fastest Lagrange and Fourier examples also reach the target in approximately 17 min at terminal voltages above the diagnostic limit of 4.2 V. A search intended for a specific cell and charger would need to enforce limits on current, voltage, temperature and slew rates before testing such waveforms.

The intermediate ramp uses two current-controlled steps, reaching the target in 27.232 min with 52.833 mAh of gross deposition. The peak charging current of 11.3272 A stays within the 15 A diagnostic limit, but the maximum sampled terminal voltage of 4.2562 V exceeds the 4.2 V limit. This example also requires a new simulation under the intended operating limits before experimental testing.

The ramp with the least deposition reduces the charging current magnitude from 2.61 A to approximately 0.5 A over 118.466 min in a single step. Gross deposition is 12.152 mAh, peak metallic inventory is 12.074 mAh and the increase in dead lithium is 0.0472 mAh. The best hold protocol by the same criterion uses a current hold followed by voltage control and deposits 14.925 mAh in 150.587 min. Both stay within the diagnostic window.

The directly sampled waveform with the least deposition reaches the target in 104.542 min and deposits 13.364 mAh. Its initial current transient reaches 24.55 A, above the diagnostic limit. The difference between gross deposition and peak inventory (11.433 mAh) indicates substantial stripping. Among the remaining minima, the Lagrange waveform stays within the diagnostic window and the Fourier waveform exceeds the current limit. Similar gross deposition and charging time can therefore conceal differences in electrical stress and dead lithium.

To distinguish the effects of peak current, timing and duration, a follow-up study could vary one feature at a time around these examples. The selected traces alone cannot isolate those effects.

Table S4 gives the archive identifiers, simulated charging times and gross deposition for the twelve protocols in Figure 3. For each grammar, we chose the fastest protocol, the one with the least deposition and an intermediate point on the observed front. We verified their Pareto membership against all successful simulations for that grammar. The three directly sampled protocols in Figure 6 are listed below. Figure 7 reuses the protocol with the least deposition in each representation.

Table S4. Archive identifiers, charging times and gross deposition for the twelve protocols shown in Figure 3.

| Family / trade-off | Archived candidate identifier | Time (min) | Gross (mAh) |
| --- | --- | --- | --- |
| Hold / fast | hold_DKL-Random_42_g022_p034 | 17.20 | 755.20 |
| Hold / intermediate | hold_GA_12345_g013_p008 | 23.07 | 70.57 |
| Hold / low damage | hold_DKL-GFlowNet_12345_g003_p051 | 150.59 | 14.93 |
| Ramp / fast | ramp_Random_67890_g015_p046 | 16.86 | 323.10 |
| Ramp / intermediate | ramp_Random_12345_g011_p061 | 27.23 | 52.83 |
| Ramp / low damage | ramp_DKL-GFlowNet_42_g017_p004 | 118.47 | 12.15 |
| Lagrange / fast | lagrange_DKL-GFlowNet_12345_g011_p046 | 17.05 | 487.15 |
| Lagrange / intermediate | lagrange_DKL-Random_67890_g012_p087 | 24.94 | 60.29 |
| Lagrange / low damage | lagrange_GA_42_g001_p028 | 137.70 | 19.48 |
| Fourier / fast | fourier_GFlowNet_67890_g004_p025 | 17.01 | 484.07 |
| Fourier / intermediate | fourier_GFlowNet_42_g040_p053 | 22.45 | 73.17 |
| Fourier / low damage | fourier_GFlowNet_12345_g021_p026 | 88.08 | 18.36 |

The three direct protocols in Figure 6 are (1) direct_GA_12345_g011_p008 (16.99 min, 324.37 mAh), (2) direct_GA_67890_g034_p091 (27.37 min, 54.47 mAh) and (3) direct_GA_42_g006_p051 (104.54 min, 13.36 mAh). All three lie on the pooled direct front. The third also appears in Figure 7 as the direct protocol with the least deposition.

## S5. Direct evolution of sampled waveforms

In the direct representation, each block specifies either current or voltage at a sequence of local times. We interpolate linearly between samples within a block. Each change of control mode starts a new block so that the interpolation never mixes amperes and volts. The nominal sample spacing of two minutes sets the resolution of the proposed command, independently of how frequently the solver reports the cell response.

When the cell reaches the target, we interpolate the command at the event time and discard all later samples. The executed portion can then serve as a genetic parent without fitting a global basis. We correct bounds, time ordering, durations and the total horizon in newly generated offspring while preserving the archived simulation results.

The sixteen mutations include point perturbation, a local bump, an early ramp, a terminal taper, a localized oscillation, a global level shift, local scaling, smoothing, time warping, duration scaling, window extension, deletion and insertion, mode substitution, reversal of a local window and creation of a plateau. The five crossover operations are a single-time splice, replacement of a local window, inheritance of alternate windows, blending within the same control mode and splicing at relative durations.

A local bump or window replacement can change a selected interval while preserving the rest of the waveform. Duration scaling and time warping allow the search to modify timing independently of amplitude. Separate early and late edits let the search explore both parts of the protocol without assuming which will be more effective.

The direct search started with 96 shared protocols per seed, generated independently of the optimized analytic waveforms. Each of twelve templates had a current-first and a voltage-first version. The templates included high and moderate constants, early and late rises and falls, pulses, multiple peaks, changes of control mode, holds followed by tapers and rise–hold–taper profiles. We added stochastic waveforms and template variations. The proposal cycle covered all 21 edit requests and the introduction of independent candidates. We logged the requested edit, any substitution and whether the candidate was selected. Blends combined only compatible control modes. The maximum absolute restriction error was $1.78 \times 10^{-1}$ across 40 test cases. All 210 operator tests (ten per operator) passed. Figure S6 shows the first 32 starting waveforms for seed 42.

We tested eight methods on directly sampled waveforms. Random and GA each used either uniform or DKL-guided selection. The masked multiscale GFlowNet used two reward weights ($\lambda = 0.5$ and $\lambda = 1.0$), each with both selection rules. The DKL model uses normalized command samples and information about their timing and control modes. The physical objectives and the rule for stopping at the first attainment of the target are unchanged.

Each of the three seeds began with 96 simulated protocols shared across methods. Each method generated 96 proposals and selected six for simulation in each of 40 generations. This yielded 92,160 proposals and 5,760 new simulations, for a total of 6,048 distinct candidate simulations including the initial designs. The mesh (20 points per configured domain) and output period (2 s) matched the analytic study. Each method received as many new simulations per seed as one analytic method in one grammar. Differences in initial design size and in the reward weights of some flow variants prevent a causal interpretation of the comparison between representations.

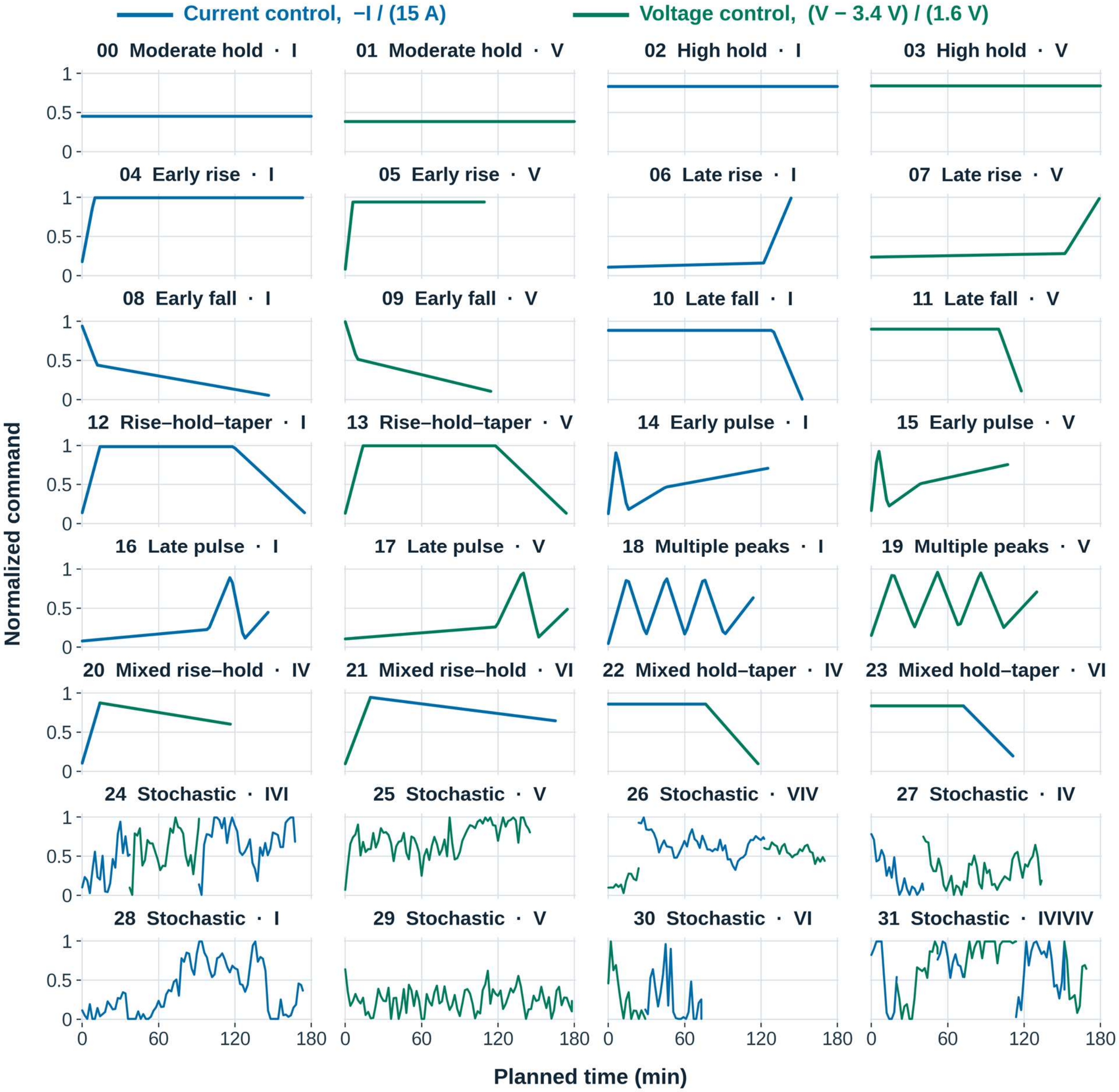

**Figure S6.** The first 32 of 96 shared direct-space commands for seed 42. Panels 00–23 show the 12 templates with current-first and voltage-first variants. Panels 24–31 show stochastic draws. The letters indicate the sequence of current (I, blue) and voltage (V, green) control. The two quantities are normalized separately. Each trace spans the proposed program before any simulator cutoff.

Of 6,048 distinct candidates, 3,540 reached the target (58.53%), including 180 of the 288 initial protocols. Numerical failures accounted for 713 cases, the waveform ended before the target in 1,534 cases and the voltage ceiling stopped 261 simulations. The direct campaign took 22,315 s (6.20 h).

Each method received 720 new simulations. The completion rates for Random and DKL-Random were 61.25% and 60.83%, respectively. For GA and DKL-GA they were 49.03% and 55.42%. GFlowNet-L05 and DKL-GFlowNet-L05 completed 71.39% and 76.81%, while GFlowNet-L10 and DKL-GFlowNet-L10 completed 44.72% and 47.22%.

The mean initial hypervolume for time and gross deposition was 0.61110. The final means across seeds were 0.61508 for Random, 0.61689 for DKL-Random, 0.64050 for GA and 0.63134 for DKL-GA. For the four flow variants in the order given above, the means were 0.61280, 0.61582, 0.61179 and 0.61236. GA had the highest mean, with one particularly favorable run and a range of 0.6258–0.6683 across seeds. GA also found both the fastest charge (16.99 min) and the charge with the least gross deposition (13.36 mAh in 104.54 min) in different seeds. Among successful charges, DKL-GA had the lowest mean gross deposition (136.63 mAh, compared with 159.77 mAh for GA).

The flow policy first chooses a layout from a finite catalogue that specifies the control blocks, their modes, timing and sample positions. It then fills disjoint groups of command values. Global anchor groups set the coarse shape, while groups covering short time windows permit local reconstruction. The analytic construction in Eq. (13) has a unique path. Here the policy can fill the groups in different orders. A partial waveform with $k$ filled groups therefore has $k$ possible predecessors, and the backward policy removes each group with probability $1/k$. The loss includes this backward probability. The reference distribution is uniform over the current layout catalogue. For each normalized value, it assigns mass 0.01 to each endpoint and spreads the remaining 0.98 uniformly over the interval.

Each replay step draws up to eight programs without replacement. The sampling rule gives equal weight to uniform sampling and to sampling in proportion to reward rank raised to the power 0.6. The policy refills groups in random order. Fresh global proposals, local masked reconstructions and large masked reconstructions enter the proposal pool in proportions 0.30, 0.40 and 0.30, respectively.

For completed charges, the utility is $-2\lambda$ times normalized charging time minus $2(1-\lambda)$ times log-transformed gross deposition, with the scales in Eq. (S2). Thus $\lambda = 0.5$ recovers the balanced utility and $\lambda = 1.0$ rewards speed alone. We evaluated both policies on all four time–plating fronts.

The parent pool retains 20% of each generation’s unsuccessful waveforms, rounding the count up to the next integer when necessary. The retained programs accumulate across generations, so rounding can raise the overall fraction above 20%. Incomplete simulations take precedence over numerical failures. Within each category, programs that came closer to the target take priority. The learned models have access to the complete evaluation history.

From the early to the late generations, mean gross deposition among successful charges fell from 312.61 to 197.70 mAh for GFlowNet-L05 and from 239.28 to 172.85 mAh for DKL-GFlowNet-L05. Over the same intervals, mean charging time rose from 41.29 to 47.96 min for GA and fell from 46.42 to 39.50 min for DKL-GA. Both $\lambda = 1.0$ variants completed charges faster on average than their balanced counterparts but deposited more lithium.

Executed GA and DKL-GA waveforms contained 26.0 and 24.4 control points on average, respectively, compared with approximately 14–18 for the flow methods. The balanced flow methods typically reached the target within one control block. These differences emerged without a complexity penalty. Figure S7 compares each requested edit with the operation actually used to generate the proposal.

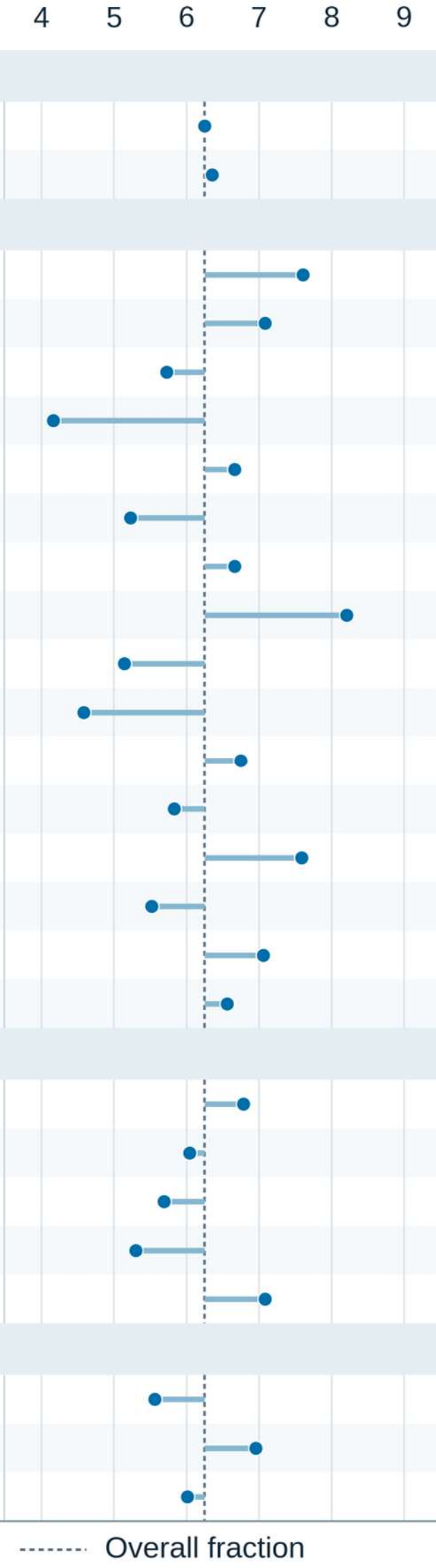

| Primary operation | All proposals | | Selected for simulation | | Selected / actual (%) |
|---|---|---|---|---|---|
| | Requested | Actual | Requested | Actual | |
| **Random draws** | | | | | |
| Random search | 23,040 | 23,040 | 1,440 | 1,440 | 6.25 |
| GA immigrant | 2,880 | 2,880 | 183 | 183 | 6.35 |
| **Genetic mutations** | | | | | |
| Point perturbation | 960 | 960 | 73 | 73 | 7.60 |
| Local bump | 960 | 960 | 68 | 68 | 7.08 |
| Early ramp | 960 | 960 | 55 | 55 | 5.73 |
| Terminal taper | 960 | 960 | 40 | 40 | 4.17 |
| Local oscillation | 960 | 960 | 64 | 64 | 6.67 |
| Global level shift | 960 | 1,319 | 52 | 69 | 5.23 |
| Local rescaling | 960 | 960 | 64 | 64 | 6.67 |
| Smoothing | 960 | 853 | 78 | 70 | 8.21 |
| Time warp | 960 | 855 | 46 | 44 | 5.15 |
| Duration scaling | 960 | 960 | 44 | 44 | 4.58 |
| Extension | 960 | 948 | 65 | 64 | 6.75 |
| Window deletion | 960 | 960 | 56 | 56 | 5.83 |
| Window insertion | 960 | 949 | 72 | 72 | 7.59 |
| Mode switch | 960 | 960 | 53 | 53 | 5.52 |
| Window reversal | 960 | 836 | 65 | 59 | 7.06 |
| Plateau | 960 | 960 | 63 | 63 | 6.56 |
| **Genetic crossovers** | | | | | |
| Single-time splice | 960 | 1,120 | 60 | 76 | 6.79 |
| Window replacement | 960 | 960 | 58 | 58 | 6.04 |
| Alternate windows | 960 | 949 | 54 | 54 | 5.69 |
| Same-mode blend | 960 | 811 | 59 | 43 | 5.30 |
| Fractional splice | 960 | 960 | 68 | 68 | 7.08 |
| **GFlowNet generation** | | | | | |
| Global generation | 13,920 | 13,920 | 774 | 774 | 5.56 |
| Local reconstruction | 18,240 | 18,240 | 1,269 | 1,269 | 6.96 |
| Large reconstruction | 13,920 | 13,920 | 837 | 837 | 6.01 |
| **All operations** | **92,160** | **92,160** | **5,760** | **5,760** | **6.25** |

**Figure S7.** Edits requested and performed across eight direct methods and three seeds. Each proposal is counted once under the requested operation and once under the operation performed after any substitution. A mutation following crossover is counted with the crossover. Dots show the fraction selected for simulation for each operation performed. The dashed line marks the overall fraction (6 of 96, 6.25%). Selection frequency alone does not indicate how well an edit performed.

## S6. Data provenance, code and reproducibility

The public PYBAMM_Optimization repository contains the source notebooks, settings, simulation records and time series. The analytic search is archived under 20261226T131216Z_four_grammars_v4_heavy_9a4437 and the direct search under 20261226T171200Z_direct_v2_heavy_7025af. The two manifests identify the completed runs and their archived files. Earlier FULL and LIGHT results are excluded from the pooled analyses.

The drawings in Figure 1a,b and Figure S1 are schematic. Figure 1c,d shows generation 17 of the ramp DKL-GFlowNet search with seed 42. The highlighted proposal came from the random portion of the batch. Figures 3, 6, 7 and S5 use archived time series. Figure S6 shows proposed starting waveforms. Figure S7 compares requested and executed operations.

## S7. Limitations and an experimental program for validation

The calculations represent a fresh cell with one parameter set at fixed temperature and include only a subset of degradation mechanisms. The plating metrics cannot establish aging rates or cycle life. The partially reversible plating model starts with no metallic lithium and permits deposition even when the negative-electrode surface potential exceeds 0 V versus $Li/Li^+$. For the ramp with the least deposition, the potential stays at least about 64 mV above that reference. The predicted 12.15 mAh therefore requires a different interpretation from plating usually associated with potentials below 0 V.

The exploratory voltage ceiling exceeds the diagnostic window. It places no general limit on current, temperature rise or slew rate, and higher-order current commands can exceed their nominal parameter bounds. Before experimental testing, the search should incorporate the manufacturer’s ratings, power and thermal limits and the capabilities of the charger. The fastest protocols and those with the least deposition should first be simulated again under those conditions, which could change the front substantially. Experiments would also require a physical safety interlock, appropriate cell preparation and instrumentation, and a validation plan.

Using the diagnostic window of 3.4–4.2 V and an absolute current of at most 15 A, 300 of 10,538 successful analytic evaluations and 34 of 3,540 successful direct evaluations stayed within both limits at every recorded sample. The least gross deposition among these cases was 12.15 mAh for the ramp and 22.16 mAh for a direct waveform. In a separate check, 39 successful Fourier programs reached sampled voltages below the nominal 2.5 V lower cutoff. None belonged to any of the four pooled analytic Pareto fronts. Removing them left those fronts unchanged. Retrospective screening cannot predict what a search enforcing the limits throughout would discover.

The spatial mesh and sampling interval limit the resolution of the simulated outcomes. Repeating simulations along all five fronts at finer resolution would help resolve near ties and check continuity at step boundaries, particularly during brief current transients. The tests of the operational grammar verify the representation of each command. The side-reaction model requires separate validation. Three independent seeds and 40 generations allow a descriptive comparison of search behavior. The range across three seeds provides little information about population uncertainty or statistical significance.

A follow-up study could compare analytic and sampled representations across several initial designs, using the same physical starting waveforms for each representation within a design. It should match the simulation budgets, operating constraints, numerical resolution and reward weights, and vary sample spacing, segment limits and basis order systematically. The present campaigns match the number of new simulations per representation, method and seed, but differ in initialization and some flow reward weights. A matched comparison would show which advantages persist as both the budget and the range of admissible waveforms increase.